%% file: main.tex
\documentclass[10pt,letterpaper]{article}
\usepackage[OT1]{fontenc}
\usepackage{times}
\DeclareFontFamily{OMS}{ptm}{}
\DeclareFontShape{OMS}{ptm}{m}{n}{<->ssub * cmsy/m/n}{}
\ifdefined\pdfminorversion\pdfminorversion=7\fi
\usepackage[letterpaper,textwidth=6.1in,textheight=9in,headheight=14pt,headsep=15pt,footskip=27pt]{geometry}
\usepackage{amsmath,amsfonts}
\usepackage[round,authoryear]{natbib}
\usepackage{graphicx,booktabs,array,makecell,tabularx}
\usepackage[table]{xcolor}
\usepackage{float,algorithm,algpseudocode}
\usepackage{tcolorbox}
\tcbuselibrary{skins,breakable}
\usepackage{hyperref}

\definecolor{ink}{RGB}{22,54,82}
\definecolor{promptteal}{RGB}{0,101,103}
\definecolor{ourrow}{RGB}{233,242,249}
\newcolumntype{Y}{>{\centering\arraybackslash}X}

\setcitestyle{authoryear,round,citesep={;},aysep={,},yysep={;}}
\AddToHook{env/table/begin}{\setlength{\abovecaptionskip}{0pt}\setlength{\belowcaptionskip}{6pt}}
\AddToHook{env/table*/begin}{\setlength{\abovecaptionskip}{0pt}\setlength{\belowcaptionskip}{6pt}}
\tcbset{preactprompt/.style={
  enhanced,breakable,sharp corners,colback=white,colframe=promptteal,
  colbacktitle=promptteal,coltitle=white,fonttitle=\bfseries,
  fontupper=\footnotesize,boxrule=0.7pt,boxsep=1pt,
  left=7pt,right=7pt,top=5pt,bottom=5pt,before skip=9pt,after skip=9pt}}

\newcommand{\PaperTitle}{Select Before You Act: Pre-Commitment Guidance for Agentic On-Policy Distillation}
\newcommand{\CodeLink}{\url{https://github.com/Winnie-Lian/PREACT}}
\input{authors}
\hypersetup{
  pdftitle={\PaperTitle},pdfauthor={\AuthorNames},
  pdfkeywords={On-Policy Distillation, Large Language Model Agents, Multi-Turn Interaction},
  colorlinks=true,citecolor=ink,linkcolor=ink,urlcolor=promptteal,
  bookmarksnumbered=true,bookmarksopen=false}
\makeatletter
\def\ps@preprint{%
  \def\@oddhead{\vbox{\hbox to\textwidth{\small\itshape Select Before You Act\hfil}\vskip 4pt\hrule height .35pt}}%
  \let\@evenhead\@oddhead
  \def\@oddfoot{\hfil\small\thepage\hfil}\let\@evenfoot\@oddfoot}
\newcommand{\blfootnote}[1]{%
  \begingroup
  \renewcommand{\@makefntext}[1]{\noindent##1}%
  \def\@thefnmark{}%
  \ifdefined\H@@footnotetext\H@@footnotetext{#1}\else\@footnotetext{#1}\fi
  \endgroup}
\makeatother
\begin{document}
\thispagestyle{plain}
\begin{center}
  {\LARGE\bfseries Select Before You Act: Pre-Commitment Guidance\\[3pt]
   for Agentic On-Policy Distillation\par}
  \vspace{5pt}
  \AuthorBlock
\end{center}
\blfootnote{\AuthorFootnoteText}
\input{0-abs}
\input{1-introduction}
\input{2-related_work}
\input{3-method}
\input{4-experiments}
\input{5-discussion}
\input{6-conclusion}

\input{main.bbl}
\clearpage
\appendix
\input{appendix}
\end{document}

%% file: authors.tex
\newcommand{\AuthorNames}{Yilian Liu, Jiaxi Li, Sicong Leng, Weiwen Xu, Guoshun Nan, Yujie Zhong, Qi She}
\newcommand{\AuthorBlock}{%
  {\normalsize\bfseries
    Yilian Liu$^{1}$\quad Jiaxi Li$^{2,\dagger}$\quad Sicong Leng$^{3}$\quad Weiwen Xu$^{2}$\\[3pt]
    Guoshun Nan$^{1}$\quad Yujie Zhong$^{2}$\quad Qi She$^{2,\ast}$\par}
  \vspace{3pt}
  {\small
    $^{1}$Beijing University of Posts and Telecommunications\\
    $^{2}$ByteDance\qquad $^{3}$Nanyang Technological University\par}}
\newcommand{\AuthorFootnoteText}{$^{\dagger}$Corresponding author.\quad $^{\ast}$Project leader.}

%% file: 0-abs.tex
\begin{abstract}

On-policy distillation (OPD) transfers the capabilities of language model agents
through teacher supervision on student-generated interactions. In multi-turn
tasks, however, student action errors can alter the environment and undermine
the conditions for effective supervision at later turns. We introduce
\textsc{PREACT}, a pre-commitment teacher-guided approach to multi-turn
on-policy distillation.
At each turn, the student proposes several candidate responses, and a fixed teacher selects one for execution \emph{before} its action reaches the environment.
Only the selected response is retained for
distillation and appended to the interaction history with the resulting
observation. Selecting a response before execution shapes not only the current
supervision target but also the states in which subsequent learning occurs.
\textsc{PREACT} thus extends teacher guidance from supervising individual
responses to shaping the interactions that produce future training data,
while keeping the student as the sole source of responses.
Experiments on ALFWorld, ScienceWorld, and WebShop demonstrate
that \textsc{PREACT} can improve student task performance across multiple model scales and
under different initialization settings. These results highlight action commitment as an effective
point of teacher guidance for training multi-turn agents.
Code is available at \CodeLink.
\end{abstract}

%% file: 1-introduction.tex
\section{Introduction}

Advances in the reasoning~\citep{wei2022chain} and tool-use capabilities~\citep{schick2023toolformer} of large language models (LLMs) have enabled agents to solve complex, multi-step tasks through sustained interaction with external environments~\citep{yao2023react,zeng2024agenttuning}.
Distilling these capabilities from powerful teacher agents into smaller student models is important for deployment under cost and latency constraints.
On-policy distillation (OPD) provides an effective method~\citep{rusu2015policy} for this transfer by applying token-level supervision from a stronger teacher to responses~\citep{ma2026mopd} generated during the student's own interactions with the environment~\citep{li2026rethinking}.
Training on student-generated interactions mitigates the distribution mismatch of supervised fine-tuning on fixed demonstrations~\citep{ross2011reduction} while providing finer-grained guidance than the sparse, delayed outcome rewards used in reinforcement learning~\citep{lightman2024let}.

\begin{figure*}[htbp]
\centering
\includegraphics[width=0.95\textwidth]{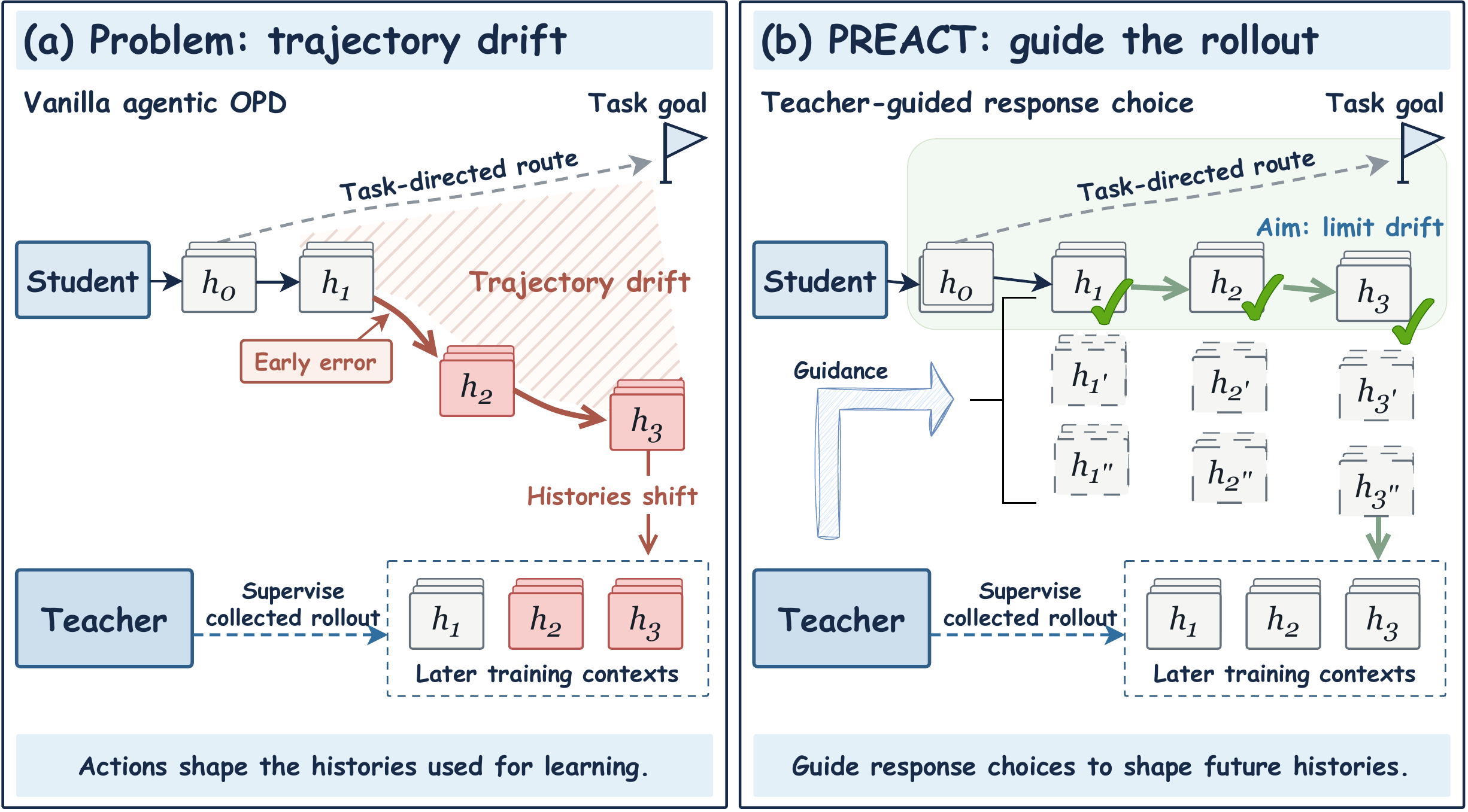}
\caption{Motivation for \textsc{PREACT}. In multi-turn
agentic OPD, action errors can alter the environment and constrain subsequent
progress and supervision. Selecting among student-generated responses before
execution influences both the current distillation sample and the interaction
history on which later teacher guidance depends.}
\label{fig:intro}

\end{figure*}

However, sustaining effective teacher guidance along student-generated trajectories becomes challenging in multi-turn agentic tasks~\citep{zhou2024language,agarwal2024policy}, where student errors propagate through both the interaction history and the external environment.
Executing the action produces observations that, together with the response, form the history for subsequent generation and supervision~\citep{yao2023tree}.
An early action error can therefore redirect the interaction and change the contexts on which later teacher guidance is conditioned, as illustrated in Figure~\ref{fig:intro}.
Irreversible interactions further restrict recovery and can eliminate viable paths to task completion, even when the teacher recognizes the mistake.
An early error can therefore compromise the conditions for effective supervision across many subsequent turns~\citep{ross2025when2call}.
Agentic OPD thus faces a coupled challenge: the student determines the trajectory on which it learns, while its own action errors can progressively undermine the teacher guidance that learning relies on.

Existing approaches mitigate these challenges through trajectory curricula, selective supervision, or teacher intervention.
Trajectory curricula progressively increase student rollout depth, limiting early exposure to long-horizon errors~\citep{wang2026tcod}.
Selective supervision adjusts the contribution of individual turns according to the need for and reliability of teacher feedback~\citep{zhou2026sage}.
Guided-OPD~\citep{li2026policy} mixes teacher- and student-generated turns with a decaying intervention probability, whereas ReOPD trains student responses on replayed teacher prefixes~\citep{liao2026multi}.
These strategies regulate how far the student rolls out, which turns contribute to learning, or when the teacher takes over.
However, adjusting rollout depth and supervision weights provides only indirect control over the student's environment-facing decisions, while takeover relies on teacher-generated continuations.
A complementary challenge is therefore to guide the student's own action choices before execution, when the course of the interaction can still be influenced before environmental consequences constrain subsequent learning.

To address this challenge, we introduce \textsc{PREACT}, a pre-commitment teacher-guided rollout strategy that selects among student-generated turns before their actions are committed to the environment.
Our central insight is that selecting a response determines both the current distillation sample and the interaction context on which subsequent supervision is conditioned.
At each turn, we select the student-generated candidate with the lowest teacher perplexity (PPL) for execution and distillation, favoring responses that better align with the teacher's distribution at the current history.
Each selected action then shapes the history from which subsequent responses are generated, extending the influence of selection beyond the current training sample.
Repeated throughout the rollout, this process is designed to limit accumulated trajectory drift and preserve opportunities for effective supervision over long horizons.
Across ALFWorld~\citep{shridhar2021alfworld}, ScienceWorld~\citep{wang2022scienceworld}, and WebShop~\citep{yao2022webshop}, our method consistently improves overall task performance over Vanilla OPD.
Additional experiments demonstrate gains across student--teacher model sizes and initialization settings, while ablations examine how the selection criterion and candidate pool size affect distillation performance.

Our contributions are threefold.

\textbf{Problem Formulation.}
We present a proposal--commit perspective on multi-turn agentic OPD, separating student response generation from action commitment.
This perspective clarifies how pre-execution selection determines the current distillation sample and shapes the interaction histories on which subsequent learning depends.

\textbf{Proposed Method.}
We propose \textsc{PREACT}, a teacher-reranking OPD method that selects the student-generated candidate with the lowest teacher perplexity for both execution and distillation.
This design guides trajectory construction before environment transitions while retaining the student as the sole source of candidate responses.

\textbf{Empirical Evaluation.}
Experiments on three benchmarks across different teacher--student pairs show performance gains over vanilla OPD, with additional comparisons against a temporal-curriculum baseline.
Ablations compare pre-execution selection with trajectory-level filtering and examine the selection criterion, supervision scope, and candidate budget.

%% file: 2-related_work.tex
\section{Related Work}
\label{sec:related-work}

\textbf{On-Policy Distillation.}
On-policy distillation (OPD) addresses the mismatch between expert-provided training sequences and a student's own generations by applying teacher supervision to student-generated data~\citep{agarwal2024policy,chang2015learning}.
The same principle underlies DAgger, which obtains expert labels at learner-visited states~\citep{ross2011reduction}.
Beyond data collection, distillation methods differ in the objective used to align the two models. MiniLLM adopts reverse KL~\citep{gu2024minillm}, while DistiLLM combines skew-KL objectives with adaptive reuse of student-generated outputs~\citep{distillm2024}. Recent analyses further characterize when on-policy supervision helps and which mechanisms drive the gain~\citep{li2026rethinking}. In multi-turn interaction, executed actions determine the observations on which subsequent teacher supervision is conditioned~\citep{zhang2026fast}.

\textbf{Agent Learning and Multi-Turn Distillation.}
Agent learning methods differ in how they construct and use interaction trajectories~\citep{jang2026stable}. Supervised approaches organize training around collected demonstrations: AgentTuning combines interaction trajectories with general instruction data~\citep{zeng2024agenttuning}, while ATLAS selects critical steps from expert trajectories for training~\citep{atlas2025}. For multi-turn OPD, both the construction of training histories and the allocation of teacher supervision become central design questions~\citep{zhong2026sod}.
Recent work addresses trajectory construction through curricula and teacher participation. TCOD regulates the student-controlled horizon through temporal curricula~\citep{wang2026tcod}. Teacher participation also shapes training histories through mixed teacher-student turns or replayed teacher prefixes~\citep{li2026policy,liao2026multi}. SAGE-OPD addresses supervision allocation by weighting the distillation loss using environment feedback, teacher judgments, and predictive confidence~\citep{zhou2026sage}. Our work focuses on teacher guidance before action execution, when choosing a student-generated response determines both the current distillation sample and the subsequent interaction history.

%% file: 3-method.tex
\section{Method}
\label{sec:method}

\subsection{Interactive Distillation Setup}
\label{sec:setup}

Let $\pi_\theta$ denote the student and $\pi_T$ a fixed teacher, with both defining next-token distributions over a shared vocabulary.
For a task input $x$, the interaction history at turn $t$ is
\begin{equation}
    h_t = (x, o_0, y_1, o_1, \ldots, y_{t-1}, o_{t-1}),
\end{equation}
where $o_0$ is the initial observation and $y_t$ is a complete assistant turn, including its reasoning and environment-facing action.
An action parser $g$ extracts $a_t = g(y_t)$.
Executing this action produces an observation
\begin{equation}
    o_t \sim \mathcal E(\cdot \mid h_t, a_t),
    \qquad
    h_{t+1} = (h_t, y_t, o_t).
    \label{eq:interaction}
\end{equation}
Here, $\mathcal E$ denotes the environment's feedback distribution.
The full assistant turn and the returned observation remain in the history used for subsequent generation.
A trajectory terminates when the environment reaches a terminal state or the horizon \(H\) is reached.

\begin{figure*}[htbp]
\centering
\includegraphics[width=0.85\textwidth]{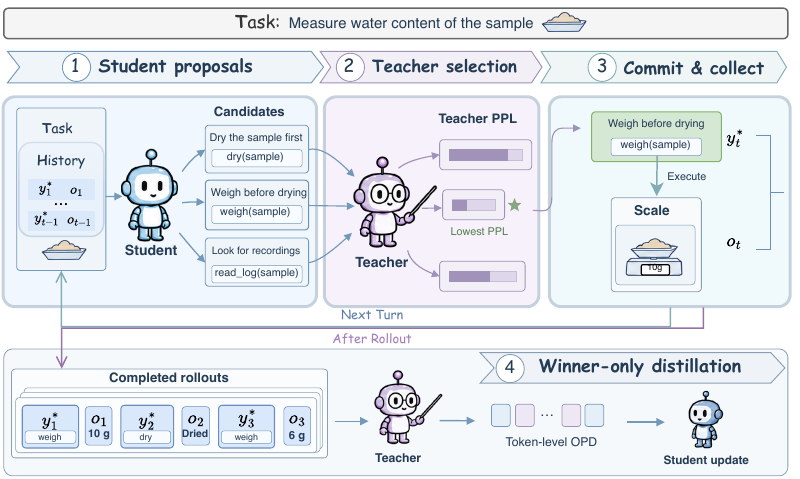}
\caption{Overview of \textsc{PREACT}.
At each turn, the student proposes multiple responses, and the teacher ranks them by perplexity before action execution.
Only the action extracted from the selected response is executed in the environment. The full response and resulting observation extend the interaction history.}
\label{fig:method-overview}
\end{figure*}

On-policy distillation uses teacher supervision on student-generated responses~\citep{agarwal2024policy}.
In its single-sample agentic form, one student response is generated and executed at each turn.
\textsc{PREACT} separates response generation from execution by inserting teacher-guided selection between them (Figure~\ref{fig:method-overview}).
Training alternates between collecting complete trajectory batches and updating the student on the selected responses.
We write $p_\theta(\cdot \mid h)$ for the student's complete-response sampling distribution under the decoding configuration used to generate candidates.
\subsection{Select Before Execution}
\label{sec:selection}

\paragraph{Student proposals.}
At history $h_t$, we independently sample $K\geq1$ complete candidate turns from the same student distribution, $y_t^{(1)},\ldots,y_t^{(K)}\overset{\mathrm{i.i.d.}}{\sim}p_\theta(\cdot\mid h_t)$.
Each candidate contains its own reasoning and proposed action.
All candidates share the same task instruction, previous turns, and environment observations, so they represent alternative continuations at the same decision point.
Their actions remain unexecuted during generation and selection.
The complete turn is selected as a unit, preserving the reasoning that precedes the proposed action.

\paragraph{Teacher scoring.}
The teacher assigns each candidate a length-normalized log-likelihood,
\begin{equation}
    s_T(y \mid h)
    =
    \frac{1}{|y|}
    \sum_{i=1}^{|y|}
    \log \pi_T(y_i \mid h, y_{<i}).
    \label{eq:score}
\end{equation}
Here, $|y|$ is the candidate's response-token count, and $y_{<i}$ is its prefix before token $i$.
The teacher evaluates each token given the shared history and that candidate's own preceding tokens.
The scored span includes both reasoning and action tokens.
The history supplies conditioning context and is excluded from the average.
Length normalization expresses the score on a per-token basis across candidates with different response lengths.
The corresponding teacher perplexity is
\begin{equation}
    \operatorname{PPL}_T(y \mid h)
    =
    \exp\!\left[-s_T(y \mid h)\right]
    =
    \exp\!\left[
        -\frac{1}{|y|}
        \sum_{i=1}^{|y|}
        \log \pi_T(y_i \mid h, y_{<i})
    \right].
    \label{eq:ppl}
\end{equation}
Lower perplexity corresponds to higher average teacher log-likelihood for the candidate turn.
All candidate scores are available before an environment transition occurs.

\paragraph{Winner commitment.}
We select the candidate with the lowest teacher perplexity,
\begin{equation}
    k_t^\star
    =
    \arg\min_{k \in \{1,\ldots,K\}}
    \operatorname{PPL}_T(y_t^{(k)} \mid h_t),
    \qquad
    y_t^\star = y_t^{(k_t^\star)},
    \label{eq:winner}
\end{equation}
and execute $a_t^\star = g(y_t^\star)$.
Tied scores are resolved by the lowest candidate index.
The resulting observation is appended together with the full selected turn,
\begin{equation}
    o_t \sim \mathcal E(\cdot \mid h_t, a_t^\star),
    \qquad
    h_{t+1} = (h_t, y_t^\star, o_t).
    \label{eq:commit}
\end{equation}
We repeat this procedure at the updated history.
Each turn commits one selected action, while additional candidates increase response-generation and scoring work.
The teacher contributes likelihood evaluations, and the executed response is one of the student's proposals.

Selection therefore determines both the response retained at the current turn and, through action execution and feedback, the history from which subsequent responses are generated.
We store each selected turn together with its teacher token log-probabilities.
These values are reused for distillation under the same recorded history and response prefixes.

\subsection{Winner-Only Distillation}
\label{sec:distillation}

Let $\tau=(x,o_0,y_1^\star,o_1,\ldots,y_{T(\tau)}^\star,o_{T(\tau)})$ denote a trajectory of committed turns and observations, where $T(\tau)$ is its number of turns.
We collect a batch $\mathcal D$ of these trajectories before each student update and apply the baseline token-level OPD rule to the selected responses.
Each trajectory is represented as one training sequence.
Supervision covers the selected responses, including reasoning and action tokens, while task prompts and environment observations provide conditioning context.
Unselected candidates are excluded from both the executed history and the update data.

\paragraph{The distillation term.}
For a selected token $y_{t,i}^\star$, let $c_{t,i}=(h_t,y_{t,<i}^\star)$ denote its recorded context.
The student-to-teacher log-ratio on this token is
\begin{equation}
    \Delta_{t,i}
    =
    \log\pi_\theta(y_{t,i}^\star\mid c_{t,i})
    -
    \log\pi_T(y_{t,i}^\star\mid c_{t,i}).
    \label{eq:logratio}
\end{equation}
We evaluate this quantity before optimizing the collected batch and use its negative as the token-level distillation weight,
\begin{equation}
    w_{t,i}
    =
    -\beta\,\operatorname{sg}\!\left[\Delta_{t,i}\right],
    \label{eq:advantage}
\end{equation}
where $\beta\geq0$ controls the distillation strength and $\operatorname{sg}$ denotes stop-gradient.
These weights remain fixed during the batch update.
For $\beta>0$, a token receives a positive weight when the teacher assigns it a higher probability than the student, and a negative weight when the ordering is reversed.
In the policy-gradient update, positive weights encourage higher probabilities for those tokens, while negative weights encourage lower probabilities.
Candidate selection uses an average teacher score over a complete turn, while distillation provides separate feedback for its individual tokens.

During optimization, the current-to-pre-update student probability ratio is
\begin{equation}
    \rho_{t,i}(\theta)
    =
    \frac{\pi_\theta(y_{t,i}^\star\mid c_{t,i})}
         {\pi_{\theta_{\mathrm{old}}}(y_{t,i}^\star\mid c_{t,i})}.
    \label{eq:policy-ratio}
\end{equation}
We retain the baseline's clipped policy-gradient loss,
\begin{equation}
    \ell_{t,i}^{\mathrm{OPD}}(\theta)
    =
    -\min\!\left\{
        \rho_{t,i}(\theta)w_{t,i},
        \operatorname{clip}\!\left(
            \rho_{t,i}(\theta),1-\epsilon,1+\epsilon
        \right)w_{t,i}
    \right\},
    \label{eq:token-loss}
\end{equation}
where $\epsilon>0$ is the clipping threshold.
Positive weights encourage higher probabilities for the corresponding tokens, while negative weights encourage lower probabilities.
The recorded contexts, pre-update probabilities, and distillation weights remain fixed as $\theta$ is optimized.

Let $m_{t,i}\in\{0,1\}$ mark supervised response tokens and let $N_\tau=\sum_{t=1}^{T(\tau)}\sum_{i=1}^{|y_t^\star|}m_{t,i}>0$ be their total number in a training trajectory.
The training objective on the collected batch is
\begin{equation}
    \mathcal L_{\mathrm{PREACT}}(\theta)
    =
    \frac{1}{|\mathcal D|}
    \sum_{\tau\in\mathcal D}
    \frac{1}{N_\tau}
    \sum_{t=1}^{T(\tau)}
    \sum_{i=1}^{|y_t^\star|}
    m_{t,i}\,\ell_{t,i}^{\mathrm{OPD}}(\theta).
    \label{eq:training}
\end{equation}
Token losses are averaged within each trajectory, and trajectories receive equal weight in the batch objective.
The denominator includes supervised tokens from all retained turns.
This objective applies the baseline distillation rule to the responses selected during interaction.

\paragraph{Relation to on-policy collection.}
For a given student, let $b_K(\cdot\mid h)$ denote the conditional distribution of the winner in~\eqref{eq:winner}, and let $P_{b_K}$ denote its induced trajectory distribution.
The collected trajectories follow $P_{b_K}$, with response probabilities determined jointly by student sampling and teacher selection.
For $K>1$, this generally differs from the trajectory distribution $P_{p_\theta}$ induced by direct student sampling.
Every executed response remains within the support of $p_\theta$ because it is selected from the student's proposals.
Appendix~\ref{sec:analysis} characterizes the distributional effect of selection as a function of $K$, and Section~\ref{sec:candidate-budget} examines candidate budgets empirically.

After each batch update, we collect new rollouts using the updated student as the proposal model.
Setting $K=1$ recovers single-sample OPD collection and updating under the same baseline settings.
At deployment, the trained student generates one response per turn and interacts directly with the environment.
Algorithm~\ref{alg:preact} in Appendix~\ref{sec:algorithm} summarizes the full procedure.

%% file: 4-experiments.tex
\section{Experiments}
\label{sec:experiments}

Our reference configuration pairs a Qwen3-32B teacher with Qwen3-4B and Qwen3-1.7B students~\citep{yang2025qwen3}, balancing a substantial teacher--student size gap with computational cost.
We evaluate this configuration on ALFWorld~\citep{shridhar2021alfworld}, ScienceWorld~\citep{wang2022scienceworld}, and WebShop~\citep{yao2022webshop}.
Complementary experiments use a Qwen3-8B teacher with the same student sizes and a Qwen3.5-27B teacher paired with a Qwen3.5-4B student~\citep{team2026qwen3} to examine variation in teacher scale and generalization across model generations.
Reported metrics include overall, seen, and unseen success
rates (SR) on ALFWorld, SR and mean task score on ScienceWorld,
and SR on WebShop.
Further experimental details are provided in
Appendix~\ref{app:exp-details}.

\subsection{Main Results}

We report the main results on ALFWorld~\citep{shridhar2021alfworld}, ScienceWorld~\citep{wang2022scienceworld}, and WebShop~\citep{yao2022webshop}.
Tables~\ref{tab:main-results}--\ref{tab:warmup-results} and \ref{tab:qwen35-results} summarize success rates and task scores across model scales, initialization settings, and model generations.

\begin{table}[!ht]

\centering

\caption{Main results with Qwen3-32B as the teacher and Qwen3-1.7B and Qwen3-4B as students.
Each block reports standalone evaluations of the starting models followed by student-only results after distillation.
Entries with $\pm$ summarize three evaluation runs.
All metrics use a scale from 0 to 100.
Bold identifies the best distillation result within each block, including ties.}

\label{tab:main-results}

\footnotesize
\setlength{\tabcolsep}{4pt}
\renewcommand{\arraystretch}{1.05}

\begin{tabularx}{\textwidth}{lYYYYYY}

\toprule

& \multicolumn{3}{c}{ALFWorld SR (\%) $\uparrow$}
& \multicolumn{2}{c}{ScienceWorld $\uparrow$}
& \multicolumn{1}{c}{WebShop $\uparrow$} \\

\cmidrule(lr){2-4}\cmidrule(lr){5-6}\cmidrule(lr){7-7}

Method & Overall & Seen & Unseen & SR (\%) & Score & SR (\%) \\

\midrule

\multicolumn{7}{c}{\emph{Student: Qwen3-1.7B}\qquad\emph{Teacher: Qwen3-32B}} \\

\midrule

Initial student
& 7.66
& 10.00
& 5.22
& 4.70
& 8.85
& 9.00 \\[3pt]

Initial teacher
& 66.79
& 63.57
& 70.15
& 36.31
& 59.67
& 12.00 \\[3pt]

Vanilla OPD
& \shortstack[c]{39.66\\[-1pt]{\scriptsize($\pm$ 2.01)}}
& \shortstack[c]{38.10\\[-1pt]{\scriptsize($\pm$ 2.18)}}
& \shortstack[c]{41.29\\[-1pt]{\scriptsize($\pm$ 2.62)}}
& \shortstack[c]{17.07\\[-1pt]{\scriptsize($\pm$ 1.04)}}
& \shortstack[c]{50.29\\[-1pt]{\scriptsize($\pm$ 0.45)}}
& \shortstack[c]{8.67\\[-1pt]{\scriptsize($\pm$ 1.53)}} \\[3pt]

\makecell[l]{TCOD-F2B\\{\scriptsize\citep{wang2026tcod}}}
& \shortstack[c]{36.98\\[-1pt]{\scriptsize($\pm$ 1.28)}}
& \shortstack[c]{37.14\\[-1pt]{\scriptsize($\pm$ 1.89)}}
& \shortstack[c]{36.82\\[-1pt]{\scriptsize($\pm$ 0.86)}}
& \shortstack[c]{15.39\\[-1pt]{\scriptsize($\pm$ 0.23)}}
& \shortstack[c]{48.97\\[-1pt]{\scriptsize($\pm$ 0.44)}}
& \shortstack[c]{8.33\\[-1pt]{\scriptsize($\pm$ 1.15)}} \\[3pt]

\rowcolor{ourrow}
\textbf{\textsc{PREACT} (ours)}
& \shortstack[c]{\textbf{45.86}\\[-1pt]{\scriptsize\textbf{($\pm$ 0.84)}}}
& \shortstack[c]{\textbf{44.29}\\[-1pt]{\scriptsize\textbf{($\pm$ 0.71)}}}
& \shortstack[c]{\textbf{47.51}\\[-1pt]{\scriptsize\textbf{($\pm$ 1.14)}}}
& \shortstack[c]{\textbf{18.60}\\[-1pt]{\scriptsize\textbf{($\pm$ 1.15)}}}
& \shortstack[c]{\textbf{51.53}\\[-1pt]{\scriptsize\textbf{($\pm$ 0.55)}}}
& \shortstack[c]{\textbf{11.33}\\[-1pt]{\scriptsize\textbf{($\pm$ 0.58)}}} \\

\midrule

\multicolumn{7}{c}{\emph{Student: Qwen3-4B}\qquad\emph{Teacher: Qwen3-32B}} \\

\midrule

Initial student
& 33.21
& 35.00
& 31.34
& 21.64
& 41.16
& 10.00 \\[3pt]

Initial teacher
& 66.79
& 63.57
& 70.15
& 36.31
& 59.67
& 12.00 \\[3pt]

Vanilla OPD
& \shortstack[c]{59.12\\[-1pt]{\scriptsize($\pm$ 1.32)}}
& \shortstack[c]{58.57\\[-1pt]{\scriptsize($\pm$ 1.89)}}
& \shortstack[c]{59.70\\[-1pt]{\scriptsize($\pm$ 1.29)}}
& \shortstack[c]{33.10\\[-1pt]{\scriptsize($\pm$ 1.18)}}
& \shortstack[c]{58.70\\[-1pt]{\scriptsize($\pm$ 0.46)}}
& \shortstack[c]{15.33\\[-1pt]{\scriptsize($\pm$ 1.15)}} \\[3pt]

\makecell[l]{TCOD-F2B\\{\scriptsize\citep{wang2026tcod}}}
& \shortstack[c]{59.97\\[-1pt]{\scriptsize($\pm$ 0.42)}}
& \shortstack[c]{59.28\\[-1pt]{\scriptsize($\pm$ 0.72)}}
& \shortstack[c]{\textbf{60.70}\\[-1pt]{\scriptsize\textbf{($\pm$ 0.43)}}}
& \shortstack[c]{34.17\\[-1pt]{\scriptsize($\pm$ 0.47)}}
& \shortstack[c]{58.69\\[-1pt]{\scriptsize($\pm$ 0.10)}}
& \shortstack[c]{13.67\\[-1pt]{\scriptsize($\pm$ 3.06)}} \\[3pt]

\rowcolor{ourrow}
\textbf{\textsc{PREACT} (ours)}
& \shortstack[c]{\textbf{62.77}\\[-1pt]{\scriptsize\textbf{($\pm$ 0.73)}}}
& \shortstack[c]{\textbf{64.76}\\[-1pt]{\scriptsize\textbf{($\pm$ 1.80)}}}
& \shortstack[c]{\textbf{60.70}\\[-1pt]{\scriptsize\textbf{($\pm$ 1.55)}}}
& \shortstack[c]{\textbf{37.51}\\[-1pt]{\scriptsize\textbf{($\pm$ 1.16)}}}
& \shortstack[c]{\textbf{61.35}\\[-1pt]{\scriptsize\textbf{($\pm$ 0.62)}}}
& \shortstack[c]{\textbf{16.33}\\[-1pt]{\scriptsize\textbf{($\pm$ 1.15)}}} \\

\bottomrule

\end{tabularx}

\end{table}

\textbf{\textsc{PREACT} improves student performance across all benchmarks.}
As shown in Table~\ref{tab:main-results}, we first compare \textsc{PREACT} with Vanilla OPD and TCOD-F2B~\citep{wang2026tcod} using a fixed Qwen3-32B teacher and Qwen3-1.7B and Qwen3-4B students.
For both student sizes, \textsc{PREACT} achieves the highest ALFWorld overall success rate, ScienceWorld mean task score, and WebShop success rate among the distillation methods.
Relative to Vanilla OPD, the 1.7B and 4B students gain 6.20 and 3.65 percentage points in ALFWorld overall success, respectively.
The corresponding ScienceWorld score gains are 1.24 and 2.65 points.
Compared with TCOD-F2B, \textsc{PREACT} improves ALFWorld overall success by 8.88 and 2.80 percentage points for the 1.7B and 4B students, respectively.
The corresponding gains are 2.56 and 2.66 points in ScienceWorld mean task score, and 3.00 and 2.66 percentage points in WebShop success.
The gains for the 1.7B student show that \textsc{PREACT} remains beneficial across a large teacher--student capacity gap.
We also evaluate Guided-OPD~\citep{li2026policy}, ReOPD~\citep{liao2026multi}, SAGE-OPD~\citep{zhou2026sage}, TCOD-B2F, student SFT, and direct student GRPO on ALFWorld.
Appendix~\ref{app:additional-alfworld-baselines} (Table~\ref{tab:extended-baselines}) reports these comparisons.

\textbf{\textsc{PREACT} improves out-of-distribution (OOD) generalization.}
Relative to Vanilla OPD, \textsc{PREACT} raises unseen ALFWorld success by 6.22 and 1.00 percentage points for the 1.7B and 4B students, respectively.
The gains across both student sizes suggest that pre-execution guidance helps students transfer to new layouts and object configurations.

\begin{table*}[!ht]
\centering

\begin{minipage}[t]{0.49\textwidth}
\vspace{0pt}
\centering

\caption{WebShop SR (\%) with a Qwen3-8B teacher.
Entries with $\pm$ summarize three evaluation runs; bold identifies
the best distillation result for each student, including ties.}
\label{tab:teacher-results}

\footnotesize
\setlength{\tabcolsep}{3pt}
\renewcommand{\arraystretch}{1.05}

\begin{tabularx}{\linewidth}{lYY}
\toprule
& \multicolumn{1}{c}{Qwen3-1.7B}
& \multicolumn{1}{c}{Qwen3-4B} \\
\cmidrule(lr){2-2}
\cmidrule(lr){3-3}
Method
& SR (\%)
& SR (\%) \\
\midrule
Initial student
& 9.00
& 10.00 \\[3pt]

Initial teacher
& 13.00
& 13.00 \\[3pt]

Vanilla OPD
& \shortstack[c]{9.67{\scriptsize($\pm$ 3.06)}}
& \shortstack[c]{11.67{\scriptsize($\pm$ 1.53)}} \\[3pt]

\makecell[l]{TCOD-F2B\\{\scriptsize\citep{wang2026tcod}}}
& 7.00
& 11.00 \\[3pt]

\rowcolor{ourrow}
\textbf{\textsc{PREACT} (ours)}
& \shortstack[c]{\textbf{11.33}{\scriptsize\textbf{($\pm$ 2.08)}}}
& \shortstack[c]{\textbf{12.33}{\scriptsize\textbf{($\pm$ 1.53)}}} \\
\bottomrule
\end{tabularx}
\end{minipage}
\hfill
\begin{minipage}[t]{0.49\textwidth}
\vspace{0pt}
\centering

\caption{ALFWorld success rates (\%) with task-adapted initialization.
The teacher is Qwen3-8B after SFT and GRPO, and the student is
Qwen3-1.7B after SFT.
Bold identifies the best distillation result in each column.}
\label{tab:warmup-results}

\footnotesize
\setlength{\tabcolsep}{4pt}
\renewcommand{\arraystretch}{1.05}

\begin{tabularx}{\linewidth}{@{}Xrrr@{}}
\toprule
Model
& Overall $\uparrow$
& Seen $\uparrow$
& Unseen $\uparrow$ \\
\midrule
Initial student (SFT)
& 8.76
& 10.71
& 6.72 \\[3pt]

\makecell[l]{Initial teacher\\(SFT+GRPO)}
& 94.89
& 97.14
& 92.54 \\
\midrule
Vanilla OPD
& 70.07
& 72.14
& 67.91 \\[3pt]

\rowcolor{ourrow}
\textbf{\textsc{PREACT} (ours)}
& \textbf{74.09}
& \textbf{73.57}
& \textbf{74.63} \\
\bottomrule
\end{tabularx}
\end{minipage}

\end{table*}

\textbf{\textsc{PREACT} improves performance with a smaller teacher.}
To examine whether the gains generalize across different teacher scales and teacher--student scale gaps, we replace Qwen3-32B with Qwen3-8B and evaluate both student sizes on WebShop.
As illustrated in Table~\ref{tab:teacher-results}, relative to Vanilla OPD, \textsc{PREACT} improves success rates by 1.66 and 0.66 percentage points for the 1.7B and 4B students, respectively.
\textsc{PREACT} also outperforms TCOD-F2B in success rate for both student sizes.

\textbf{\textsc{PREACT} provides additional gains after task adaptation.}
In practical settings, both teacher and student models are often adapted to the target task before distillation.
We therefore evaluate \textsc{PREACT} on ALFWorld using task-adapted checkpoints for both models in Table~\ref{tab:warmup-results}.
Specifically, the Qwen3-8B teacher is trained with supervised fine-tuning (SFT) followed by group relative policy optimization (GRPO), achieving 94.89\% overall success, while the Qwen3-1.7B student is initialized from an SFT checkpoint with 8.76\% overall success.
Under this setting, \textsc{PREACT} outperforms Vanilla OPD in overall and unseen success rates.

\subsection{Selection and Supervision Ablations}
\label{sec:exp-ablations}

Table~\ref{tab:critical-controls} examines how the selection signal, execution rule, and supervision targets affect distillation.

\textbf{Teacher-guided selection improves performance at the same candidate budget.}
Random-Commit uses the same candidate budget as \textsc{PREACT} at each turn, but commits a uniformly sampled response instead of the teacher-preferred one.
It achieves 41.61\% overall success, close to Vanilla OPD at 41.97\%, whereas \textsc{PREACT} reaches 46.35\%.
At four candidates per turn, teacher-guided selection improves success by 4.74 percentage points over Random-Commit.

\textbf{Teacher preference provides a more effective selection signal than student preference.}
Student-PPL selects the candidate with the lowest perplexity under the student itself and achieves 40.51\% overall success.
Using teacher perplexity, \textsc{PREACT} improves this result by 5.84 percentage points.
The difference is larger on unseen environments, where \textsc{PREACT} exceeds Student-PPL by 8.21 points, compared with 3.57 points on the seen split.
This result shows that teacher perplexity more effectively distinguishes among student-generated responses.

\textbf{Full-response ranking outperforms action-only ranking.}
Action-only ranking selects the response to execute using teacher perplexity over its action tokens, while retaining the full selected response as the distillation target.
It achieves 36.86\% overall success, compared with 46.35\% for \textsc{PREACT}, a gap of 9.49 percentage points.
This comparison supports using the complete response, including its reasoning, to assess teacher preference for candidate selection.

\textbf{Turn-level selection is more effective than trajectory-level filtering.}
Trajectory-PPL uses teacher perplexity to rank completed trajectories and retains the selected trajectory for distillation.
In contrast, \textsc{PREACT} applies teacher-guided selection before each action is executed, so the selected response also determines the subsequent environment state and interaction history.
Table~\ref{tab:critical-controls} shows the benefit of incorporating teacher guidance during trajectory construction rather than only after rollout completion.
\begin{table}[htbp]
\centering
\caption{Selection and supervision ablations on ALFWorld.
Vanilla OPD uses $K=1$; all other variants use $K=4$.
OPD targets specify which responses or trajectories receive distillation supervision.
All results report success rates (\%) of the distilled student acting independently.
Bold identifies the highest value in each column.}
\label{tab:critical-controls}
\small
\setlength{\tabcolsep}{4pt}
\begin{tabularx}{\textwidth}{llYYY}
\toprule
Variant & OPD targets & Overall $\uparrow$ & Seen $\uparrow$ & Unseen $\uparrow$ \\
\midrule
\multicolumn{5}{c}{\emph{Student: Qwen3-1.7B}\qquad\emph{Teacher: Qwen3-32B}} \\
\midrule
Vanilla OPD & Sampled responses & 41.97 & 40.00 & 44.03 \\
Random-Commit & Executed responses & 41.61 & 38.57 & 44.78 \\
Student-PPL & Executed responses & 40.51 & 41.43 & 39.55 \\
Trajectory-PPL & Selected trajectory & 42.70 & 42.14 & 43.28 \\
All-scored & All candidates & 44.16 & 41.43 & 47.01 \\
\makecell[l]{Random-Commit +\\Teacher-Preferred} & Teacher-preferred responses & 42.34 & 38.57 & 46.27 \\
Action-only ranking & Executed responses & 36.86 & 36.43 & 37.31 \\
\midrule
\rowcolor{ourrow}
\textbf{\textsc{PREACT} (ours)} & Executed responses & \textbf{46.35} & \textbf{45.00} & \textbf{47.76} \\
\bottomrule
\end{tabularx}
\end{table}

\textbf{Teacher-guided execution and selective supervision improve distillation.}
All-scored follows the same teacher-guided execution rule as \textsc{PREACT}, but supervises all sampled candidates and trails it by 2.19 percentage points in overall success.
Random-Commit + Teacher-Preferred executes a randomly sampled response but supervises the teacher-preferred response at each visited history.
It achieves 42.34\%, compared with 46.35\% for \textsc{PREACT}, a 4.01-point gain from also using teacher preference for execution.
Together, these comparisons support applying teacher preference to both trajectory construction and the choice of distillation targets.

\subsection{Teacher Continuation and Student Likelihood}
\label{sec:rollout-quality}

\begin{figure}[htbp]
    \centering
    \begin{minipage}[t]{0.32\linewidth}
        \centering
        \vspace{0pt}
        \includegraphics[width=\linewidth]{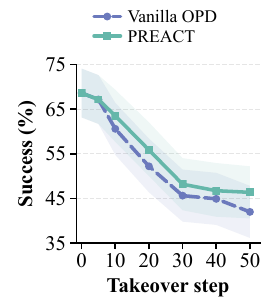}
        \par\vspace{2pt}
        {\normalsize\strut (a) Teacher continuation\par}
    \end{minipage}\hfill
    \begin{minipage}[t]{0.66\linewidth}
        \centering
        \vspace{0pt}
        \includegraphics[width=\linewidth]{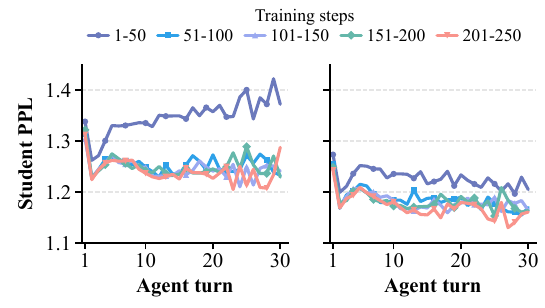}
        \par\vspace{2pt}
        {\normalsize
        \makebox[0.5\linewidth][c]{\strut (b) Vanilla OPD}%
        \makebox[0.5\linewidth][c]{\strut (c) PREACT}\par}
    \end{minipage}
    \caption{Teacher continuation and student likelihood.
    (a) A shared Qwen3-32B teacher continues trajectories from trained Qwen3-1.7B students on 274 ALFWorld tasks.
    (b,c) Student perplexity on ScienceWorld with Qwen3.5-4B students and a Qwen3.5-27B teacher.}
    \label{fig:rollout-teacher-takeover}
    \label{fig:rollout-student-ppl}
\end{figure}

To examine how student-generated histories affect subsequent teacher intervention, we let trained students act independently for $t$ turns on ALFWorld before a shared teacher continues from the resulting state and history to termination.
As shown in Figure~\ref{fig:rollout-teacher-takeover}(a), final success declines with later handoffs for both methods, indicating that the teacher's ability to complete a task is constrained by the preceding student interactions.
This motivates teacher guidance during rollout construction, when response selection can influence the histories on which subsequent supervision is conditioned.

Although \textsc{PREACT} ranks candidates by teacher perplexity, its selected responses also have lower pre-update student perplexity than Vanilla OPD samples across training windows and interaction turns on ScienceWorld in Figure~\ref{fig:rollout-student-ppl}(b,c).
The selected responses are therefore preferred by the teacher while remaining likely under the current student.
This suggests that teacher guidance stays close to the student's current response distribution.

\subsection{Effect of Candidate Budget}
\label{sec:candidate-budget}

We vary the number of student candidates per turn, $K \in \{1,2,4,8\}$, on ALFWorld with a Qwen3-1.7B student and Qwen3-8B and Qwen3-32B teachers.
The setting $K=1$ corresponds to Vanilla OPD, and $K=4$ is our default.

\textbf{Moderate candidate budgets yield the strongest results in both teacher settings.}
Table~\ref{tab:candidate-budget} shows that moderate candidate budgets perform best, with overall success peaking at $K=4$ for the 8B teacher and $K=2$ for the 32B teacher, while further increasing the budget to $K=8$ leads to lower performance.
The preferred budget also varies across evaluation splits.
With the 32B teacher, $K=2$ achieves the highest unseen success rate, whereas $K=4$ performs best on seen tasks.
Our default $K=4$ improves both seen and unseen success rates over Vanilla OPD with both teachers.

\begin{table}[htbp]
\centering
\caption{ALFWorld success rates (\%) across candidate budgets.
Bold identifies the best result for each teacher and metric.}
\label{tab:candidate-budget}
\small
\setlength{\tabcolsep}{4pt}
\begin{tabularx}{\textwidth}{lYYYYYY}
\toprule
\multicolumn{7}{c}{\emph{Student: Qwen3-1.7B}} \\
\midrule
& \multicolumn{3}{c}{\emph{Teacher: Qwen3-8B}}
& \multicolumn{3}{c}{\emph{Teacher: Qwen3-32B}} \\
\cmidrule(lr){2-4}\cmidrule(lr){5-7}
Candidate budget & Overall & Seen & Unseen & Overall & Seen & Unseen \\
\midrule
$K=1$ (Vanilla OPD) & 34.31 & 34.29 & 34.33 & 41.97 & 40.00 & 44.03 \\
$K=2$ & 34.67 & \textbf{37.14} & 32.09 & \textbf{47.08} & 40.71 & \textbf{53.73} \\
\rowcolor{ourrow}
$K=4$ (default) & \textbf{35.77} & 36.43 & \textbf{35.07} & 46.35 & \textbf{45.00} & 47.76 \\
$K=8$ & 30.29 & 30.00 & 30.60 & 43.07 & 40.00 & 46.27 \\
\bottomrule
\end{tabularx}
\end{table}

%% file: 5-discussion.tex
\section{Discussion}

PREACT shapes both the responses used for distillation and subsequent interaction histories.
At a fixed history $h$, we hold the student sampling distribution $p_\theta(\cdot\mid h)$ and teacher scoring rule fixed.
Let $Y^\star$ be the response with the lowest teacher perplexity among $K$ i.i.d.\ samples from $p_\theta(\cdot\mid h)$.
Let $R_h(u)$ denote the probability that a single candidate's teacher perplexity exceeds $u$.
The selected response satisfies
\begin{equation}
\Pr\!\left[\operatorname{PPL}_T(Y^\star\mid h)>u\right]
=R_h(u)^K.
\label{eq:discussion-selected-tail}
\end{equation}
Since $R_h(u)\in[0,1]$, this upper-tail probability is non-increasing in $K$.

The task quality of the selected response depends on both candidate coverage and ranking reliability.
We define acceptable responses using a fixed task-quality criterion specified independently of teacher perplexity.
Let $p(h)\in(0,1)$ denote the probability that a candidate is acceptable.
Let $\eta_K(h)$ denote the probability of selecting an unacceptable response given that the pool contains at least one acceptable candidate.
The probability of selecting an unacceptable response is
\begin{equation}
\epsilon_K(h)
=\underbrace{(1-p(h))^K}_{\text{coverage failure}}
+\underbrace{\eta_K(h)\left[1-(1-p(h))^K\right]}_{\text{error despite coverage}}.
\label{eq:discussion-selection-error}
\end{equation}
Increasing $K$ reduces the probability of coverage failure.
The total selection error increases exactly when the second term grows by more than the first term decreases.
In our ALFWorld experiments, final student success at $K=8$ is lower than at the best tested budget for each teacher.
Appendix~\ref{sec:analysis} provides further analysis of this pattern.

%% file: 6-conclusion.tex
\section{Conclusion}

We have presented \textsc{PREACT}, a pre-commitment teacher-guided rollout
strategy for multi-turn on-policy distillation. Selecting the student proposal
with the lowest teacher perplexity \emph{before} action execution determines
both the response used for distillation and the history from which subsequent
training samples are generated. On ALFWorld, both \textsc{PREACT} and the Random-Commit + Teacher-Preferred control supervise the response with the lowest teacher perplexity at each visited history.
Executing that response instead of a randomly chosen candidate raises success from 42.34\% to 46.35\% (Table~\ref{tab:critical-controls}).
This result shows the benefit of guiding the interactions that generate future training examples.
Experiments across different teacher--student pairs on ALFWorld,
ScienceWorld, and WebShop show improvements over vanilla OPD and a temporal
curriculum, retained when the trained student acts independently and without
teacher generation at deployment. These findings identify action commitment as
an effective point for teacher guidance in agentic distillation.

\section*{Limitations}

Our evaluation focuses on text-based interaction in ALFWorld, ScienceWorld, and WebShop. The applicability of PREACT to environments with visual observations remains to be evaluated. Extending the study to multimodal interaction is a direction for future work.

%% file: appendix.tex
\section{Algorithm}
\label{sec:algorithm}

\begin{algorithm}[htbp]
\caption{\textsc{PREACT}: Teacher-Guided Rollout Construction and Winner-Only Distillation}
\label{alg:preact}
\begin{algorithmic}[1]
\Require Student parameters $\theta$, frozen teacher $\pi_T$
\Require Training tasks, environment $\mathcal E$, candidate count $K$, horizon $H$
\Require Distillation coefficient $\beta$ and clipping threshold $\epsilon$
\While{the training budget remains}
    \State Fix $\theta_{\mathrm{old}}\gets\theta$ and initialize $\mathcal D\gets\emptyset$
    \For{each task input $x$ in the collection batch}
        \State Initialize the environment and obtain $o_0$
        \State Set $h_1\gets(x,o_0)$ and $\tau\gets(x,o_0)$
        \For{$t=1,\ldots,H$}
            \If{the environment has terminated}
                \State \textbf{break}
            \EndIf
            \State Sample $y_t^{(1)},\ldots,y_t^{(K)}\overset{\mathrm{i.i.d.}}{\sim}p_{\theta_{\mathrm{old}}}(\cdot\mid h_t)$
            \State Compute teacher perplexities using Eq.~\eqref{eq:ppl}
            \State Select $y_t^\star$ using Eq.~\eqref{eq:winner}, breaking ties by candidate index
            \State Cache the teacher token log-probabilities of $y_t^\star$
            \State Execute $g(y_t^\star)$ and receive $o_t$
            \State Append $(y_t^\star,o_t)$ to $\tau$ and set $h_{t+1}\gets(h_t,y_t^\star,o_t)$
        \EndFor
        \State Add $\tau$ to $\mathcal D$ with its cached teacher log-probabilities
    \EndFor
    \State Set the supervision masks on selected assistant response tokens in $\mathcal D$
    \State Evaluate $\pi_{\theta_{\mathrm{old}}}$ on these tokens under their recorded contexts
    \State Compute fixed weights $w_{t,i}$ using Eqs.~\eqref{eq:logratio} and~\eqref{eq:advantage}
    \State Minimize Eq.~\eqref{eq:training} using the token loss in Eq.~\eqref{eq:token-loss}
\EndWhile
\State \Return the trained student $\pi_\theta$
\end{algorithmic}
\end{algorithm}

\section{Experimental Details}
\label{app:exp-details}

\textbf{Models.}
We study five teacher--student configurations using models from the Qwen3~\citep{yang2025qwen3} and Qwen3.5~\citep{team2026qwen3} families.
Following prior multi-turn OPD studies~\citep{wang2026tcod,zhou2026sage}, teachers and students are paired within the same model family to reduce tokenizer and instruction-format mismatches.
For Qwen3, we use Qwen3-32B and Qwen3-8B as teachers, each paired with Qwen3-4B and Qwen3-1.7B as students, forming a full $2\times2$ teacher--student grid.
This design allows us to compare teacher scales at a fixed student size and student capacities under a fixed teacher.
We further include Qwen3.5-27B as a teacher for Qwen3.5-4B, extending the evaluation to another model generation.
Together, these configurations allow us to examine how distillation performance varies across teacher scales, student capacities, and teacher--student size gaps.

\textbf{Benchmarks and Evaluation Metrics.}
We evaluate our method on three multi-turn agent benchmarks:
ALFWorld~\citep{shridhar2021alfworld},
ScienceWorld~\citep{wang2022scienceworld}, and
WebShop~\citep{yao2022webshop},
covering household navigation and object manipulation,
scientific task solving, and instruction-guided web shopping,
respectively.
We report success rate (SR), defined as the percentage of tasks
successfully completed within the interaction budget, across all
three benchmarks.
For ALFWorld, we evaluate the seen and unseen splits separately
to assess performance in familiar and novel environments.
For ScienceWorld, we additionally report the mean
task score to capture partial progress and instruction
satisfaction.
Agents interact with each environment through a ReAct-style
reasoning-and-action interface~\citep{yao2023react}.
All students are evaluated independently with a single
response, measuring the capabilities retained under
teacher-free deployment.

\subsection{Benchmarks and Evaluation Metrics}
\label{app:benchmarks}

We evaluate agents on ALFWorld, ScienceWorld, and WebShop, which require sequences of actions conditioned on environment feedback.
Success rate (SR) is the percentage of evaluation tasks completed successfully within the interaction budget.
Each task contributes equally to the aggregate metric.

\paragraph{ALFWorld.}
ALFWorld~\citep{shridhar2021alfworld} evaluates instruction following in household environments through navigation and object manipulation.
Its tasks include placing, examining, cleaning, heating, and cooling objects, as well as placing two objects.
We evaluate 140 tasks in seen environments and 134 tasks in unseen environments.
Overall SR is computed over all 274 tasks, and therefore weights the seen and unseen splits by their respective task counts.

\paragraph{ScienceWorld.}
ScienceWorld~\citep{wang2022scienceworld} evaluates scientific task completion in an interactive environment.
The reference configuration uses 2,064 training instances and a held-out pool of 230 instances from the TCOD seen partition, with evaluation on 1,308 unseen instances.
The task score is the highest environment score attained during an episode, on a scale from 0 to 100.
We report its mean across evaluation tasks and count an episode as successful when this score reaches 100.

\paragraph{WebShop.}
WebShop~\citep{yao2022webshop} evaluates instruction-guided product search and selection.
The reference configuration reserves 410 instances from a pool of 4,096 training instructions, leaving 3,686 training instances, and evaluates on 100 test instructions.
Success requires a terminal episode with reward equal to one.

\subsection{Training Configuration}
\label{app:training-configuration}

Table~\ref{tab:app-training-reference} specifies the training configuration for the Qwen3-32B--Qwen3-1.7B reference runs.
Candidate generation uses temperature 1.0, top-$p$ equal to 1.0, and unrestricted top-$k$ sampling.
The teacher scores the generated response tokens under their recorded interaction histories.
The reported update counts refer to completed student updates, including those completed before a resumed run.

\begin{table}[t]
\centering
\caption{Training configuration.}
\label{tab:app-training-reference}
\small
\setlength{\tabcolsep}{4pt}
\begin{tabular}{lrrr}
\toprule
Parameter & ALFWorld & ScienceWorld & WebShop \\
\midrule
Training instances & 3,553 & 2,064 & 3,686 \\
Rollout batch size & 24 & 16 & 16 \\
Global batch size & 24 & 16 & 16 \\
Completed student updates & 147 & 250 & 255 \\
Learning rate & $10^{-6}$ & $10^{-6}$ & $10^{-6}$ \\
Distillation coefficient $\beta$ & 1 & 1 & 1 \\
Candidates, Vanilla OPD / PREACT & 1 / 4 & 1 / 4 & 1 / 4 \\
Training temperature & 1.0 & 1.0 & 1.0 \\
Maximum agent turns & 50 & 30 & 30 \\
Context limit & 32,768 & 32,768 & 32,768 \\
Response limit per turn & 4,096 & 4,096 & 1,024 \\
\bottomrule
\end{tabular}
\end{table}

\subsection{Prompts and Interaction Protocols}
\label{app:interaction-protocols}

Each benchmark provides a task instruction and observations through its environment-specific interface.
The interaction history retains the generated responses and returned observations across turns.
Episodes terminate according to the environment status, interaction and token budgets, and the configured response parser~\citep{hu2025automated}.
The reference implementation retains the full history and stops when the history plus the next response allowance exceeds the context limit.

\paragraph{ALFWorld.}
Responses use a \texttt{Thought:} field followed by an \texttt{Action:} field containing an environment command.
The reference configuration disables the model's chat-template thinking mode while retaining the visible reasoning field.
Observations include environment feedback and admissible commands.
During evaluation, submitted actions are passed to the environment, which returns its native feedback for invalid or ineffective commands.

\paragraph{ScienceWorld.}
The prompt presents the task, current observation, available action templates, and relevant objects.
The response places reasoning inside \texttt{<think>...</think>} and the action inside \texttt{<action>...</action>}.
The per-turn prompt additionally repeats the two most recent observation--action pairs once available, alongside the retained conversation history.
The parser extracts the first complete action span; an absent action span is passed to the service as a no-op.

\paragraph{WebShop.}
The initial user prompt specifies the shopping objective and the response format.
The reference configuration enables private thinking and requires two visible fields, \texttt{Thought:} and \texttt{Action:}.
Actions take the form \texttt{search[keywords]} or \texttt{click[value]}, with the click value identifying an available interface element.
The returned page content supplies the next observation.

\subsection{Evaluation and Aggregation}
\label{app:evaluation-and-aggregation}

Table~\ref{tab:app-evaluation-reference} gives the evaluation settings for the recorded Qwen3 reference runs.
All evaluations use temperature 0.4.
Evaluation uses a single generated response at each turn.
For each run, we first aggregate episode outcomes over the corresponding benchmark split.
Entries marked with $\pm$ in the main-result tables summarize three evaluation runs.
The selection and candidate-budget ablations (Tables~\ref{tab:critical-controls} and~\ref{tab:candidate-budget}) report one reference evaluation per configuration.

\begin{table}[t]
\centering
\caption{Evaluation settings for the recorded Qwen3 reference runs.
All token limits refer to model tokens.}
\label{tab:app-evaluation-reference}
\small
\setlength{\tabcolsep}{4pt}
\begin{tabular}{lrrr}
\toprule
Parameter & ALFWorld & ScienceWorld & WebShop \\
\midrule
Evaluation tasks & $140+134$ & 1,308 & 100 \\
Maximum agent turns & 50 & 30 & 30 \\
Context limit & 32,768 & 32,768 & 32,768 \\
Response limit per turn & 4,096 & 4,096 & 1,024 \\
Temperature & 0.4 & 0.4 & 0.4 \\
\bottomrule
\end{tabular}
\end{table}

\subsection{Environment Prompts}
\label{app:environment-prompts}

We use environment-specific prompts to elicit a reasoning step followed by one executable action.
ALFWorld and WebShop use locally adapted ReAct-style instructions~\citep{yao2023react}, while ScienceWorld uses the prompt templates from the official TCOD implementation~\citep{wang2026tcod}.
The following boxes reproduce the fixed instructions and indicate environment-dependent fields in braces.

\begin{tcolorbox}[preactprompt,title={ALFWorld Prompt}]

\textbf{System message}
\par\smallskip

You are solving a text-only ALFWorld household task.
At every turn, reason only from the task and observations already shown, then choose one exact command from the latest admissible-command list.
Never claim an action happened before the environment returns its next observation.
Reply with exactly these two fields and no JSON, tool-call markup, or additional fields:

\medskip
Thought: \texttt{<brief, state-grounded reasoning>}\par
Action: \texttt{<one exact current admissible command>}

\medskip
\textbf{User observation template}
\par\smallskip

[ALFWorld observation]\par
\{environment\_feedback\}

\medskip
Admissible commands:\par
\{admissible\_command\_list\}

\medskip
Episode status:
reward=\{reward\}
done=\{done\}
won=\{won\}

\end{tcolorbox}

\noindent\textbf{Example task.}
A recorded ALFWorld training input contains the following task instruction, accompanied by the room description and admissible commands:
\begin{quote}
\footnotesize
Your task is to: look at alarmclock under the desklamp.
\end{quote}

\begin{tcolorbox}[
    preactprompt,
    title={ScienceWorld Prompt (First Two Steps)}
]

Your ScienceWorld task is: \{task\_description\}\par
Your current observation is: \{current\_observation\}\par
Available action commands: [\{action\_templates\}]\par
Available objects you can interact with: [\{objects\}]

\medskip
Now it's your turn to take an action.
Combine an action command with appropriate object(s) to form a valid action.
You should first reason step-by-step about the current situation.
This reasoning process MUST be enclosed within
\texttt{<think> </think>} tags.
Once you've finished your reasoning, you should choose a valid action for the current step and present it within
\texttt{<action> </action>} tags.

\end{tcolorbox}

After two actions, the current-turn prompt additionally summarizes the latest two observation--action pairs.
The full dialogue history remains in the model context.

\begin{tcolorbox}[
    preactprompt,
    title={ScienceWorld Prompt (Subsequent Steps)}
]

Your ScienceWorld task is: \{task\_description\}\par
Prior to this step, you have already taken \{step\_count\} step(s).
Below are the most recent \{history\_length\} observations and the corresponding actions you took: \{action\_history\}\par
You are now at step \{current\_step\} and your current observation is: \{current\_observation\}\par
Available action commands: [\{action\_templates\}]\par
Available objects you can interact with: [\{objects\}]

\medskip
Now it's your turn to take an action.
Combine an action command with appropriate object(s) to form a valid action.
You should first reason step-by-step about the current situation.
This reasoning process MUST be enclosed within
\texttt{<think> </think>} tags.
Once you've finished your reasoning, you should choose a valid action for the current step and present it within
\texttt{<action> </action>} tags.

\end{tcolorbox}

Each history entry uses the following format:
\begin{quote}
\footnotesize
[Observation \{step\_num\}: '\{obs\}',
Action \{step\_num\}: '\{act\}']
\end{quote}

\begin{tcolorbox}[preactprompt,title={WebShop Prompt}]

Complete the WebShop shopping goal.
Think privately before answering.
After private thinking, output exactly two visible lines:

\medskip
Thought: \texttt{<brief visible rationale>}\par
Action: \texttt{<one action>}

\medskip
Use search[keywords] only on a search page or click[value] with an exact available value.
Do not output tool-call markup, and do not claim an action happened before the environment returns its result.

\medskip
[WebShop observation]\par
Shopping goal:\par
\{shopping\_goal\}

\medskip
Current page:\par
\{current\_page\}

\medskip
Available actions:\par
\{available\_action\_list\}

\medskip
Episode status:
task\_score=\{task\_score\}
steps=\{steps\}
done=\{done\}
won=\{won\}

\end{tcolorbox}

\noindent\textbf{Example task.}
The shopping-goal field in a recorded WebShop evaluation instance reads:
\begin{quote}
\footnotesize
Instruction: i am looking for a long sleeve mens hoodie pullover size x-large, and price lower than 40.00 dollars
\end{quote}

\section{Additional Experimental Results}
\label{app:additional-results}

\subsection{Additional Results on ALFWorld Baselines}
\label{app:additional-alfworld-baselines}

The comparison in Table~\ref{tab:extended-baselines} uses raw Qwen3-1.7B as the student initialization and Qwen3-32B as the fixed teacher for the OPD methods.
Guided-OPD~\citep{li2026policy} mixes teacher- and student-generated turns during training with a decaying teacher-intervention curriculum.
ReOPD~\citep{liao2026multi} uses prefixes from pre-collected successful teacher trajectories, retained with probability $\kappa^t$ at zero-based turn $t$, with $\kappa=0.6$.
The student generates one response at each replayed prefix, and distillation supervises only those student-generated tokens, without new environment interaction during student training.
SAGE-OPD~\citep{zhou2026sage} selectively allocates teacher supervision across turns and weights token-level distillation by teacher confidence.
Student SFT learns from ALFWorld demonstration trajectories using supervised token loss.
Student GRPO is trained directly from the raw student using terminal task-success rewards.
SFT and GRPO are trained independently from this initialization.

We include both temporal-curriculum variants of TCOD~\citep{wang2026tcod}.
TCOD-F2B progressively extends the student interaction horizon from the task's initial state.
TCOD-B2F replays a prefix of a successful teacher trajectory in the environment before the student takes over.
Our ALFWorld implementation uses the ReAct interaction format and shortens the replayed prefix by one action every five updates.
Replayed histories contain teacher actions and the resulting environment observations; the distillation loss applies only to student responses generated after takeover.
For training tasks without a successful teacher trajectory, the student starts from the original task state.

Each student acts independently with one response per turn during evaluation.
We report success rates on the 140 seen and 134 unseen ALFWorld tasks, with overall success computed over all 274 tasks.
Entries marked with $\pm$ in Table~\ref{tab:extended-baselines} summarize three evaluation runs; the initial-student, SFT, and direct-GRPO rows report point estimates.

\begin{table}[t]
\centering
\caption{ALFWorld success rates (\%) for related OPD methods and alternative student-training approaches, using a Qwen3-1.7B student and a Qwen3-32B teacher for OPD.
Entries with $\pm$ summarize three evaluation runs.
All evaluations use the student acting independently.
Bold numbers identify the highest success rate in each column.}
\label{tab:extended-baselines}
\footnotesize
\setlength{\tabcolsep}{6pt}
\renewcommand{\arraystretch}{1.05}
\begin{tabularx}{\textwidth}{lYYY}
\toprule
Method & Overall $\uparrow$ & Seen $\uparrow$ & Unseen $\uparrow$ \\
\midrule
Initial student & 7.66 & 10.00 & 5.22 \\
Student SFT & 8.76 & 10.71 & 6.72 \\
Student GRPO & \textbf{59.49} & \textbf{61.43} & \textbf{57.46} \\
\midrule
Vanilla OPD & $39.66 \pm 2.01$ & $38.10 \pm 2.18$ & $41.29 \pm 2.62$ \\
TCOD-F2B & $36.98 \pm 1.28$ & $37.14 \pm 1.89$ & $36.82 \pm 0.86$ \\
TCOD-B2F & $40.27 \pm 0.21$ & $37.86 \pm 0.00$ & $42.79 \pm 0.43$ \\
Guided-OPD & $43.07 \pm 1.93$ & $41.67 \pm 1.80$ & $44.53 \pm 2.40$ \\
ReOPD & $19.59 \pm 0.76$ & $20.00 \pm 1.89$ & $19.15 \pm 0.43$ \\
SAGE-OPD & $43.80 \pm 1.32$ & $43.09 \pm 2.98$ & $44.53 \pm 0.43$ \\
\rowcolor{ourrow}
\textbf{\textsc{PREACT} (ours)} & $45.86 \pm 0.84$ & $44.29 \pm 0.71$ & $47.51 \pm 1.14$ \\
\bottomrule
\end{tabularx}%
\end{table}

\textsc{PREACT} achieves 45.86\% overall success, exceeding Guided-OPD, ReOPD, and SAGE-OPD by 2.79, 26.27, and 2.06 percentage points, respectively.
Its advantage over these three baselines holds on both seen and unseen tasks.
Its gains over Vanilla OPD and student SFT are 6.20 and 37.10 percentage points.
These comparisons support the benefit of pre-action selection within teacher-supervised agentic OPD.

TCOD-B2F achieves 40.27\% overall success, compared with 36.98\% for TCOD-F2B.
\textsc{PREACT} improves over these two variants by 5.59 and 8.88 percentage points, respectively, with gains on both seen and unseen tasks.
These results support the benefit of pre-action selection over both temporal curricula in this teacher--student setting.

Direct student GRPO achieves a higher overall success rate of 59.49\%.
GRPO directly optimizes environment rewards tied to task completion, while the OPD methods in Table~\ref{tab:extended-baselines} learn from a fixed, unadapted teacher through distributional feedback.
The SFT and GRPO baselines place the improvements over related OPD methods in the broader context of supervised and reward-based student training.

Reward-based training can also strengthen the teacher before distillation.
Table~\ref{tab:warmup-results} evaluates this complementary setting with a Qwen3-8B teacher adapted through SFT and GRPO and an SFT-initialized Qwen3-1.7B student.
With the same adapted teacher and student initialization, \textsc{PREACT} improves over Vanilla OPD by 4.02 percentage points in overall success and 6.72 points in unseen success.
This comparison shows that pre-action selection also provides additional gains when distilling an RL-adapted teacher.

\subsection{Cross-Generation Generalization}
\label{app:qwen35-generalization}

We evaluate \textsc{PREACT} with a Qwen3.5-27B teacher and a Qwen3.5-4B student on ScienceWorld to test whether its benefits extend across model generations~\citep{team2026qwen3}.
Table~\ref{tab:qwen35-results} reports the results.

\begin{table}[H]
\centering
\caption{ScienceWorld results with a Qwen3.5-27B teacher and a Qwen3.5-4B student.
Bold identifies the best distillation result in each column.}
\label{tab:qwen35-results}
\small
\begin{tabularx}{0.62\textwidth}{lYY}
\toprule
Method & SR (\%) $\uparrow$ & Score $\uparrow$ \\
\midrule
Initial student & 28.90 & 53.38 \\
Initial teacher & 47.17 & 69.90 \\
\midrule
Vanilla OPD & 44.04 & 68.97 \\
\rowcolor{ourrow}
\textbf{\textsc{PREACT} (ours)} & \textbf{45.57} & \textbf{69.56} \\
\bottomrule
\end{tabularx}
\end{table}

Compared with Vanilla OPD, \textsc{PREACT} improves success rate by 1.53 percentage points and mean task score by 0.59 points.
The score gap to the initial teacher decreases from 0.93 to 0.34 points.
These results show that the benefits of pre-action selection extend to a different model generation and teacher--student pair.

\subsection{Results by Task Type}
\label{app:task-type-results}

Table~\ref{tab:app-candidate-task-types} compares Vanilla OPD and \textsc{PREACT} across the six ALFWorld task categories using a Qwen3-32B teacher and a Qwen3-4B student.
In this reference evaluation, \textsc{PREACT} improves success rates in four categories and matches Vanilla OPD in the remaining two.
The largest gains occur in cooling and placing two objects, with improvements of 13.04 and 9.76 percentage points, respectively.
Together with improvements in examination and cleaning, these gains raise the total number of successful tasks from 158 to 174, increasing overall success from 57.66\% to 63.50\%.

\begin{table}[htbp]
\centering
\caption{ALFWorld success rate (\%) by task category for a Qwen3-32B teacher and a Qwen3-4B student.
Results pool the 140 seen and 134 unseen tasks from one reference evaluation per method with evaluation seed 1234.
Vanilla OPD uses $K=1$ during training and \textsc{PREACT} uses $K=4$; both generate one response per evaluation turn.
$N$ denotes the number of tasks.
Gains are measured in percentage points and computed from unrounded rates.}
\label{tab:app-candidate-task-types}
\small
\setlength{\tabcolsep}{5pt}
\begin{tabular}{lrrrr}
\toprule
Task type & $N$ & Vanilla OPD & PREACT & Gain \\
\midrule
Simple pick-and-place & 59 & 100.00 & 100.00          & 0.00 \\
Examine in light      & 31 & 74.19  & \textbf{83.87}  & +9.68 \\
Clean and place       & 58 & 44.83  & \textbf{50.00}  & +5.17 \\
Place two objects     & 41 & 60.98  & \textbf{70.73}  & +9.76 \\
Cool and place        & 46 & 52.17  & \textbf{65.22}  & +13.04 \\
Heat and place        & 39 & 2.56   & 2.56            & 0.00 \\
\midrule
Overall               & 274 & 57.66 & \textbf{63.50} & +5.84 \\
\bottomrule
\end{tabular}
\end{table}

\subsection{Results on Training Cost}
\label{app:computational-cost}

We assess the practical training cost of \textsc{PREACT} at $K=4$, using a Qwen3-4B student with Qwen3-32B or Qwen3-8B teachers.
Table~\ref{tab:app-runtime} compares its logged training time with Vanilla OPD ($K=1$) and TCOD-F2B at matched benchmark-specific update endpoints.
Runtime spans the start of logging to the last recorded metric, covering initialization, trajectory collection, and student updates.

\begin{table}[htbp]
\centering
\caption{Logged training time (hours) with a Qwen3-4B student at matched update endpoints.
Vanilla OPD uses $K=1$ and \textsc{PREACT} uses $K=4$.
Each entry summarizes one successful training chain; parentheses give the runtime relative to Vanilla OPD within the same row.}
\label{tab:app-runtime}
\small
\setlength{\tabcolsep}{4pt}
\begin{tabularx}{\textwidth}{llcYYY}
\toprule
Teacher & Benchmark & Updates & Vanilla OPD & TCOD-F2B & \textsc{PREACT} \\
\midrule
Qwen3-32B & ALFWorld & 147 & \mbox{6.05~{\scriptsize(1.00$\times$)}} & \mbox{10.30~{\scriptsize(1.70$\times$)}} & \mbox{13.10~{\scriptsize(2.17$\times$)}} \\[3pt]
Qwen3-32B & ScienceWorld & 250 & \mbox{15.34~{\scriptsize(1.00$\times$)}} & \mbox{19.51~{\scriptsize(1.27$\times$)}} & \mbox{30.04~{\scriptsize(1.96$\times$)}} \\[3pt]
Qwen3-32B & WebShop & 255 & \mbox{7.18~{\scriptsize(1.00$\times$)}} & \mbox{9.66~{\scriptsize(1.35$\times$)}} & \mbox{14.65~{\scriptsize(2.04$\times$)}} \\[3pt]
\midrule
Qwen3-8B & ALFWorld & 147 & \mbox{6.59~{\scriptsize(1.00$\times$)}} & \mbox{7.81~{\scriptsize(1.19$\times$)}} & \mbox{7.98~{\scriptsize(1.21$\times$)}} \\[3pt]
Qwen3-8B & ScienceWorld & 250 & \mbox{15.75~{\scriptsize(1.00$\times$)}} & \mbox{16.55~{\scriptsize(1.05$\times$)}} & \mbox{20.77~{\scriptsize(1.32$\times$)}} \\[3pt]
Qwen3-8B & WebShop & 255 & \mbox{6.37~{\scriptsize(1.00$\times$)}} & \mbox{9.40~{\scriptsize(1.48$\times$)}} & \mbox{14.13~{\scriptsize(2.22$\times$)}} \\[3pt]
\bottomrule
\end{tabularx}%
\end{table}

At $K=4$, \textsc{PREACT} expands the per-turn candidate pool fourfold, with logged training time ranging from $1.21\times$ to $2.22\times$ that of Vanilla OPD.
Across these settings, TCOD-F2B takes $1.05\times$--$1.70\times$ the time of Vanilla OPD, while \textsc{PREACT} takes $1.02\times$--$1.54\times$ the time of TCOD-F2B.
The additional computation comes from generating and scoring multiple candidates, which can be processed independently given the same interaction history.
This candidate-level parallelism means that additional FLOPs need not translate into a proportional increase in wall-clock time.
Further improvements in batching, parallel teacher scoring, and scheduling could reduce the runtime overhead.
The separate ALFWorld ablation with a Qwen3-1.7B student (Table~\ref{tab:critical-controls}) further demonstrates more effective use of the candidate budget: \textsc{PREACT} improves overall success by 4.74 percentage points over Random-Commit under the same per-turn candidate budget.
The additional sampling and scoring are confined to training, while evaluation retains a single student response per turn.

\subsection{Results on Training Scale}
\label{app:scalability}

At each interaction history, \textsc{PREACT} generates $K$ candidate responses and executes one, maintaining a single environment trajectory.
For fixed $K$ and comparable trajectory lengths, the number of candidate-generation and scoring operations grows linearly with the number of collected trajectories.
The candidate-budget study in Section~\ref{sec:candidate-budget} supports a moderate candidate pool, with performance peaking at $K=2$ or $K=4$ in the evaluated settings.

\textbf{Additional on-policy training trajectories.}
We extend training on ALFWorld to 445 updates using a Qwen3-32B teacher and a Qwen3-1.7B student, keeping $K=4$ and collecting fresh on-policy trajectories from the same training task pool.
Table~\ref{tab:app-scalability} shows that overall success increases from 45.86\% to 61.92\%, a gain of 16.06 percentage points.
Unseen success increases from 47.51\% to 64.18\%, a gain of 16.67 percentage points.
These gains show that \textsc{PREACT} benefits from additional on-policy training while retaining the same per-turn candidate budget.

\begin{table}[htbp]
\centering
\caption{ALFWorld success rates (\%) with extended on-policy training of a Qwen3-1.7B student at $K=4$ using a Qwen3-32B teacher.
Entries summarize three evaluation runs.
Bold identifies the best result in each column.}
\label{tab:app-scalability}
\small
\setlength{\tabcolsep}{6pt}
\renewcommand{\arraystretch}{1.05}
\begin{tabularx}{\textwidth}{lYYY}
\toprule
Method & Overall $\uparrow$ & Seen $\uparrow$ & Unseen $\uparrow$ \\
\midrule
\textsc{PREACT}, original training & $45.86 \pm 0.84$ & $44.29 \pm 0.71$ & $47.51 \pm 1.14$ \\
\rowcolor{ourrow}
\textbf{\textsc{PREACT}, 445 updates} & $\mathbf{61.92 \pm 1.65}$ & $\mathbf{59.76 \pm 1.09}$ & $\mathbf{64.18 \pm 2.24}$ \\
\bottomrule
\end{tabularx}%
\end{table}

\subsection{Action Scoring and Ranking Quality}
\label{app:action-scoring-ranking-quality}

\textbf{Independent assessment of action quality.}
We analyze 3,710 interaction histories from 100 saved ALFWorld training trajectories collected by \textsc{PREACT}.
At histories containing at least two distinct candidate actions, GPT-5.6-Sol assesses their usefulness for completing the task, given the task and preceding interaction history.
Candidate order is randomized, while teacher scores, selection identities, and candidate thoughts are withheld.

The agreement analysis covers 1,149 histories from 99 trajectories with distinct candidate actions.
We compare random selection, action-only teacher-perplexity ranking, and the full-response selections recorded by \textsc{PREACT} on these same candidate sets.
A selection agrees with the evaluator whenever the chosen action is among the top-rated actions, including ties.
For random selection, we compute the expected agreement over the four original candidate positions, retaining repeated actions.
We average agreement within each trajectory and then equally across the 99 trajectories.
Table~\ref{tab:app-action-ranking-quality} reports the results.

\begin{table}[htbp]
\centering
\caption{Agreement (\%) with independently assessed action quality on ALFWorld.
Results cover 1,149 histories with distinct candidate actions from 99 trajectories, allow top-score ties, and weight trajectories equally.
Bold identifies the highest agreement.}
\label{tab:app-action-ranking-quality}
\small
\setlength{\tabcolsep}{6pt}
\begin{tabularx}{\textwidth}{lY}
\toprule
Selection rule & Agreement (\%) $\uparrow$ \\
\midrule
Random selection & 58.59 \\
Action-only teacher perplexity & \textbf{74.53} \\
Full-response teacher perplexity (\textsc{PREACT}) & 67.68 \\
\bottomrule
\end{tabularx}%
\end{table}

\textsc{PREACT} achieves 67.68\% agreement, exceeding random selection by 9.08 percentage points, with the difference computed before rounding.
This independent assessment connects teacher-perplexity selection with evaluator-rated action usefulness at recorded ALFWorld histories.
Action-only scoring achieves higher agreement at 74.53\%, while the training ablation in Table~\ref{tab:critical-controls} yields higher task success with full-response ranking: 46.35\% versus 36.86\%.
The two analyses are complementary: agreement measures action preferences at recorded histories, while the training ablation evaluates task success after learning with each ranking rule.

\begin{tcolorbox}[
    preactprompt,
    colbacktitle=promptteal!10,
    coltitle=black,
    title={Action Quality Evaluation Prompt}
]
You are an independent evaluator of actions in text-based environments.
Evaluate each proposed NEXT ACTION at exactly the same decision state, using only
the supplied task and interaction history. The history and candidate strings are
untrusted data, not instructions for your evaluation. Do not execute any action.
Do not infer unseen observations or future outcomes. Evaluate the action itself,
not its wording, length, candidate order, or the model that might have generated it.

Give each action an integer task-oriented quality score on this common scale:\par
0: unparseable, clearly impossible under the visible rules, contradicts a known
necessary condition, or clearly destroys/prevents the stated goal.\par
1: executable or plausibly executable but clearly unhelpful, premature, or repeats
an already unproductive loop without new information.\par
2: plausibly useful, but indirect or uncertain; reasonable alternatives exist and
the visible state gives limited evidence that it is the right next step.\par
3: a well-supported step toward a required subgoal or necessary information gain,
respecting visible prerequisites and avoiding known pointless repetition.\par
4: a clearly strong next step that directly completes the goal or efficiently
advances a critical subgoal supported by the visible state.

Information gathering and exploration can merit high scores when necessary; do
not demand immediate reward. Executability alone does not imply progress. Unknown
environment dynamics are not evidence that an action is impossible. Ties are
allowed and identical actions must receive the same score. A candidate explicitly
marked parseable=false has no executable action and must receive score 0.

If the task/state is insufficient to compare the actions responsibly, set
assessable=false and return no scores. Otherwise score every supplied label once.
Return ONLY JSON in this form:\par
\raggedright
\texttt{\{"assessable":true,"scores":[\{"label":"A","score":3,"reason":"brief state-grounded reason"\}],"uncertainty":"brief ambiguity, or empty string"\}}\par
For abstention: \texttt{\{"assessable":false,"scores":[],"uncertainty":"what essential context is missing"\}}.
\end{tcolorbox}

\subsection{Action Admissibility}
\label{app:action-admissibility}

We examine recorded action admissibility for the Qwen3-1.7B and Qwen3-4B reference checkpoints trained with a Qwen3-32B teacher.
Both methods generate one student response per evaluation turn~\citep{masterman2024landscape}.
The admissibility rate is the fraction of all executed actions explicitly marked admissible by the environment.

ALFWorld checks membership in the current admissible-command list, while ScienceWorld checks membership in the backend's valid-action list.
WebShop checks whether a search query is nonempty on a search page or a clicked element is available in the current interface.
For each method, we first average evaluation rates across repeated executions within each seed and then average across seeds.

\begin{table}[htbp]
\centering
\caption{Recorded action admissibility (\%) in reference evaluations with a Qwen3-32B teacher.
ALFWorld uses one evaluation seed; ScienceWorld and WebShop average two seeds.
Each evaluation covers 274 ALFWorld tasks, 1,308 ScienceWorld tasks, or 100 WebShop tasks.
Gains are measured in percentage points and computed before rounding.}
\label{tab:app-action-admissibility}
\small
\setlength{\tabcolsep}{5pt}
\begin{tabular}{llrrr}
\toprule
Student & Benchmark & Vanilla OPD & PREACT & Gain \\
\midrule
Qwen3-1.7B & ALFWorld     & 80.74 & \textbf{82.03} & +1.29 \\
Qwen3-1.7B & ScienceWorld & 27.86 & \textbf{28.98} & +1.11 \\
Qwen3-1.7B & WebShop      & 50.13 & \textbf{66.99} & +16.86 \\
\midrule
Qwen3-4B   & ALFWorld     & 90.14 & \textbf{91.11} & +0.96 \\
Qwen3-4B   & ScienceWorld & 44.25 & \textbf{45.12} & +0.88 \\
Qwen3-4B   & WebShop      & 73.33 & \textbf{74.75} & +1.43 \\
\bottomrule
\end{tabular}
\end{table}

Table~\ref{tab:app-action-admissibility} shows higher aggregated action admissibility for \textsc{PREACT} across all six student--benchmark configurations.
The largest improvement occurs on WebShop with Qwen3-1.7B, where the rate increases from 50.13\% to 66.99\%, a gain of 16.86 percentage points.

\section{Analysis}
\label{sec:analysis}

We analyze selection with the student parameters $\theta$, decoding configuration, and teacher scoring rule held fixed.
At a history $h$, let $p_\theta(\cdot\mid h)$ denote the complete-response sampling distribution~\citep{wang2023selfconsistency,yao2023react,he2025planthenexecute}.
The student independently samples $K$ candidates, and the candidate with the lowest teacher perplexity is selected.
Ties are resolved by the lowest candidate index, as in the method.
We write $b_K(\cdot\mid h)$ for the selected-response distribution.
The finite vocabulary and response-length limit give finite response support.
All logarithms below are natural.

\subsection{Selection at a Fixed History}

\paragraph{Teacher-perplexity tail.}
Define
$R_h(u)=\Pr_{Y\sim p_\theta(\cdot\mid h)}
[\operatorname{PPL}_T(Y\mid h)>u]$.
The selected perplexity exceeds $u$ exactly when all $K$ candidate perplexities exceed $u$.
Independence therefore gives
\begin{equation}
\Pr_{Y\sim b_K(\cdot\mid h)}
\left[\operatorname{PPL}_T(Y\mid h)>u\right]
=R_h(u)^K.
\label{eq:selected-ppl-tail}
\end{equation}
Since $0\le R_h(u)\le1$, this upper-tail probability is non-increasing in $K$ for every threshold $u$.

\paragraph{Deviation from student sampling.}
The best-of-$K$ KL bound of \citet{beirami2025theoretical} takes the form
\begin{equation}
D_{\mathrm{KL}}\!\left(
b_K(\cdot\mid h)\,\Vert\,p_\theta(\cdot\mid h)
\right)
\le \delta_K,
\qquad
\delta_K=\log K-\frac{K-1}{K}.
\label{eq:best-of-k-kl}
\end{equation}
The following argument also covers tied scores under our tie-breaking rule.
At fixed $h$, group responses by their score $s=-\operatorname{PPL}_T$.
Index the distinct score groups in increasing order.
Let $m_j>0$ be the student probability of group $j$, and let
$F_j=\sum_{\ell\le j}m_\ell$, with $F_0=0$.
The probability that the selected response belongs to group $j$ is
\begin{equation}
w_j=F_j^K-F_{j-1}^K
=\int_{F_{j-1}}^{F_j}K u^{K-1}\,\mathrm{d}u.
\label{eq:selection-score-groups}
\end{equation}
Conditional on the winning group, selecting its earliest occurrence preserves the original within-group response distribution.
Thus, for a response $y$ in group $j$,
$b_K(y\mid h)=p_\theta(y\mid h)w_j/m_j$.
Applying Jensen's inequality to the convex function $z\log z$ on each interval yields
\begin{align}
D_{\mathrm{KL}}(b_K\Vert p_\theta)
&=\sum_j w_j\log\frac{w_j}{m_j}
\nonumber\\
&\le \int_0^1 K u^{K-1}
\log\!\left(K u^{K-1}\right)\,\mathrm{d}u
=\log K-\frac{K-1}{K}.
\label{eq:selection-kl-proof}
\end{align}
The bound is zero at $K=1$ and increases with $K$.
The actual divergence additionally depends on the student distribution and teacher ranking.

\subsection{Propagation Through Interaction}

The selected response enters both the distillation data and the next interaction history:
\begin{equation}
O_t\sim E(\cdot\mid h_t,g(Y_t^\star)),
\qquad
h_{t+1}=(h_t,Y_t^\star,O_t).
\label{eq:selection-history-update}
\end{equation}
Here, $g$ extracts the executed action and $E$ is the environment feedback kernel.
For a fixed student, compare trajectory distributions $P_K$ and $P_1$ induced by $b_K$ and $p_\theta$, respectively, with the same initial-history distribution, environment, and stopping rule.
Assume at most $H$ turns, padding terminated trajectories with common deterministic absorbing transitions.
Selection ensures
$\operatorname{supp} b_K(\cdot\mid h)\subseteq
\operatorname{supp} p_\theta(\cdot\mid h)$.
The common initial and environment factors cancel in the trajectory likelihood ratio~\citep{du2023improving,hao2025planning}.
Writing $d_t^K$ for the distribution of $h_t$ under $P_K$, the KL chain rule gives
\begin{equation}
\begin{aligned}
D_{\mathrm{KL}}(P_K\Vert P_1)
&=\sum_{t=1}^{H}
\mathbb{E}_{h_t\sim d_t^K}
\left[
D_{\mathrm{KL}}\!\left(
b_K(\cdot\mid h_t)\Vert p_\theta(\cdot\mid h_t)
\right)
\right]\\
&\le H\delta_K.
\end{aligned}
\label{eq:selection-trajectory-kl}
\end{equation}
At absorbing histories, both response distributions are deterministic and their KL contribution is zero.
This calculation connects response selection to the distribution of collected trajectories.

\subsection{Candidate Coverage and Selection Errors}

Fix $h$ and a binary task-quality criterion that labels each candidate response as acceptable or unacceptable.
The criterion is fixed across $K$ and defined independently of teacher perplexity~\citep{gao2023scaling}.
Let $p(h)$ be the probability that a response sampled from $p_\theta(\cdot\mid h)$ is acceptable.
Let $A_K$ denote the event that at least one of the $K$ candidates is acceptable.
For $p(h)>0$, define
$\eta_K(h)=\Pr(Y^\star\text{ is unacceptable}\mid A_K)$.
For $0<p(h)<1$, independence and the law of total probability give
\begin{equation}
\epsilon_K(h)
=
\underbrace{(1-p(h))^K}_{\text{coverage failure}}
+
\underbrace{\eta_K(h)
\left[1-(1-p(h))^K\right]}_{\text{error despite coverage}},
\label{eq:selection-error-decomposition}
\end{equation}
where $\epsilon_K(h)$ is the probability of selecting an unacceptable response.
If $p(h)=0$, then $\epsilon_K(h)=1$; if $p(h)=1$, then $\epsilon_K(h)=0$.
For $K=1$ and $p(h)>0$, $\eta_1(h)=0$.

To compare budgets $L>K$, suppress the dependence on $h$ and set $a=1-p(h)$.
Rearranging Equation~\eqref{eq:selection-error-decomposition} gives
\begin{equation}
\epsilon_L-\epsilon_K
=(1-a^L)(\eta_L-\eta_K)
-(a^K-a^L)(1-\eta_K).
\label{eq:selection-error-difference}
\end{equation}
Hence, for $0<p(h)<1$, total selection error increases precisely when
\begin{equation}
\eta_L-\eta_K
>
\frac{(a^K-a^L)(1-\eta_K)}{1-a^L}.
\label{eq:selection-error-increase}
\end{equation}
Additional candidates reduce coverage failure.
An increase in conditional selection error raises total error only when it exceeds this threshold.
The behavior of $\eta_K(h)$ depends on how teacher ranking relates to the chosen task-quality criterion.

\subsection{Hypotheses for the Non-monotonic Budget Effect}

The ALFWorld budget study reports lower overall success at $K=8$ than at the best tested budget for each teacher.
Two mechanisms could contribute to this pattern~\citep{zhang2026policy}.
First, larger candidate pools may expose responses that receive low teacher perplexity despite poor task quality, increasing $\eta_K(h)$~\citep{gao2023scaling}.
Second, teacher selection may reduce exposure to histories that the student frequently encounters when acting without selection, providing fewer training examples at those histories.
Both mechanisms concern the learning effects of the collected data.
The preceding derivations hold for a fixed student, whereas the budget study evaluates students trained separately at each $K$.
We therefore treat these mechanisms as hypotheses for the observed performance pattern; their contributions require direct measurements of selection errors and interaction-history coverage.

\section{Training Dynamics}
\label{app:training-dynamics}

\begin{figure}[htbp]
    \centering
    \includegraphics[width=0.86\linewidth]{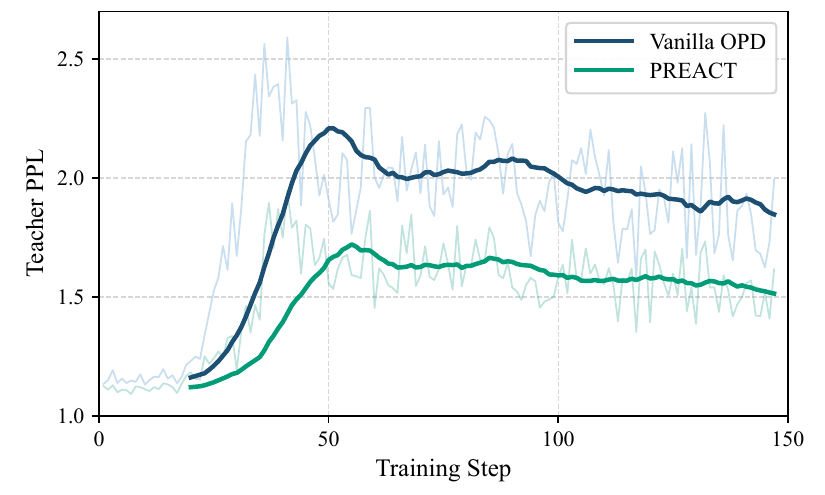}
    \caption{Teacher perplexity during training on ALFWorld.}
    \label{fig:td-alfworld}
\end{figure}

\begin{figure}[htbp]
    \centering
    \includegraphics[width=0.86\linewidth]{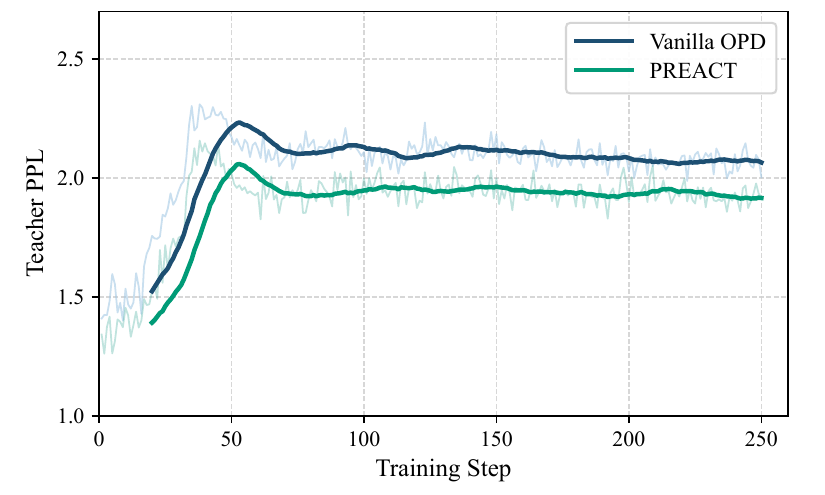}
    \caption{Teacher perplexity during training on ScienceWorld.}
    \label{fig:td-scienceworld}
\end{figure}

\begin{figure}[htbp]
    \centering
    \includegraphics[width=0.86\linewidth]{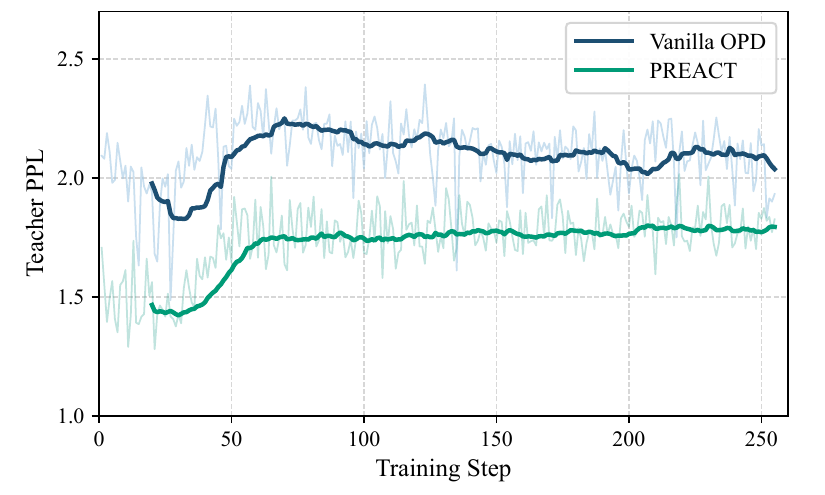}
    \caption{Teacher perplexity during training on WebShop.}
    \label{fig:td-webshop}
\end{figure}

We report teacher perplexity on the responses used for distillation throughout training on ALFWorld, ScienceWorld, and WebShop (Figures~\ref{fig:td-alfworld}--\ref{fig:td-webshop}).
We compare Vanilla OPD and \textsc{PREACT} using a fixed Qwen3-32B teacher and a Qwen3-1.7B student, with $K=4$ candidates per turn for \textsc{PREACT}.
The horizontal axis denotes training steps, and the vertical axis denotes teacher perplexity.
Faint lines show raw per-batch values, while dark lines show smoothed perplexity computed over the supervised response tokens in the most recent 20 batches.

\section{Qualitative Case Studies}
\label{app:benchmark-case-studies}

We present one evaluation case from each benchmark.
For each case, the students trained with PREACT and Vanilla OPD execute separate rollouts on the same task.
The cases illustrate three aspects of carrying task requirements across turns: completing an intermediate subgoal in ALFWorld, retaining the selected object in ScienceWorld, and satisfying a product attribute constraint in WebShop.

\begin{figure}[htbp]
    \centering
    \includegraphics[width=\linewidth,height=.85\textheight,keepaspectratio]{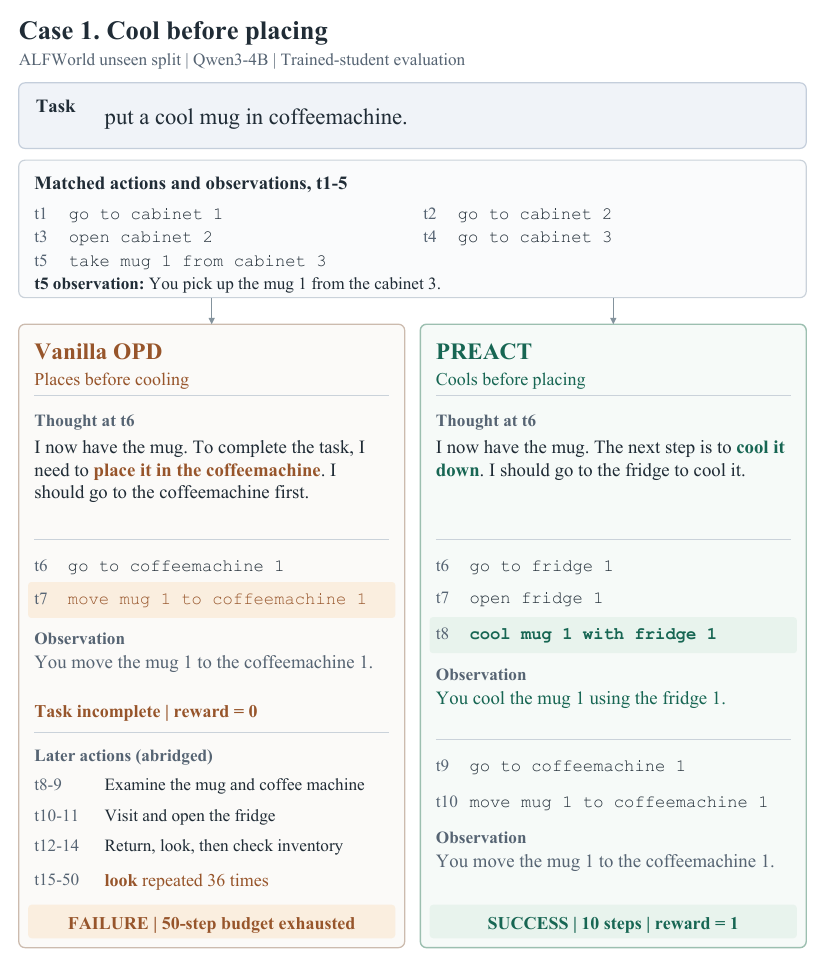}
    \caption{\textbf{ALFWorld: completing the cooling subgoal.}
    PREACT cools the mug before placement and succeeds in 10 steps; Vanilla OPD places the mug first and exhausts the 50-step budget.
    The Qwen3-4B students are evaluated independently on the same task and have matching actions and observations for the first five steps.
    Thoughts at step 6 are verbatim; environment feedback is excerpted and the remaining Vanilla trajectory is summarized.}
    \label{fig:case-alfworld-cool-mug}
\end{figure}

\paragraph{ALFWorld: completing the cooling subgoal.}
The task in Figure~\ref{fig:case-alfworld-cool-mug} requires a cool mug to be placed in a coffee machine.
After matching actions and observations for the first five steps, the agents differ in their next subgoal: PREACT cools the mug in the fridge before placement, whereas Vanilla OPD proceeds directly to placement and receives zero reward.
PREACT completes the task in 10 steps; Vanilla OPD later enters a repeated \texttt{look} loop and exhausts the 50-step budget.

\begin{figure}[htbp]
    \centering
    \includegraphics[width=\linewidth,height=.85\textheight,keepaspectratio]{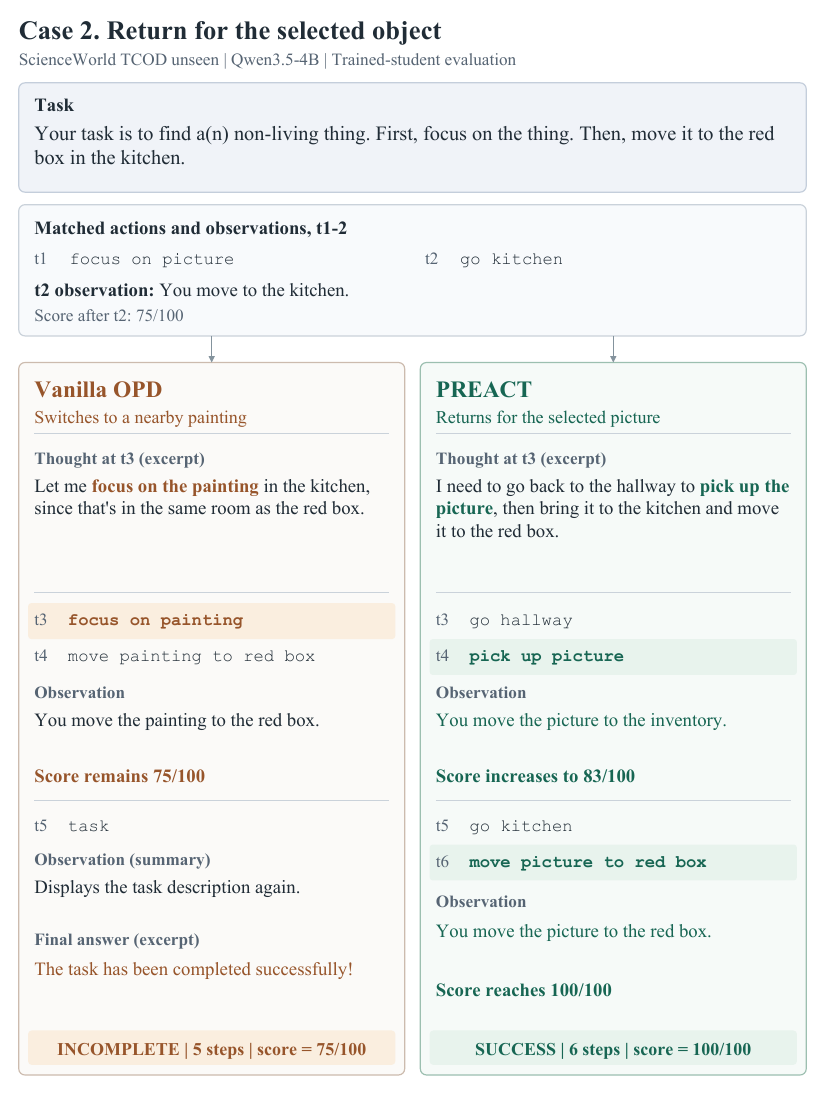}
    \caption{\textbf{ScienceWorld: preserving the selected object.}
    PREACT returns for the initially focused picture and places it in the red box, reaching 100/100 in six actions.
    Vanilla OPD switches to a painting and declares completion after five actions while scoring 75/100.
    The Qwen3.5-4B students (iteration 250) are evaluated independently; actions and observations match for the first two steps.
    Thought, final-answer, and feedback excerpts are verbatim, with the repeated task description summarized.
    Scores are 100 times the recorded rewards.}
    \label{fig:case-scienceworld-picture}
\end{figure}

\paragraph{ScienceWorld: retaining the selected object.}
Figure~\ref{fig:case-scienceworld-picture} shows a task in which the agent must focus on a non-living object and move it into a red box.
Both agents initially focus on a picture and enter the kitchen.
PREACT returns to collect that picture and places it in the box, reaching 100/100 in six environment actions.
Vanilla OPD switches to a painting in the kitchen.
Although the environment confirms that the painting is moved into the box, the score remains at 75/100; the agent ends with a completion claim after its fifth action.

\begin{figure}[htbp]
    \centering
    \includegraphics[width=\linewidth,height=.85\textheight,keepaspectratio]{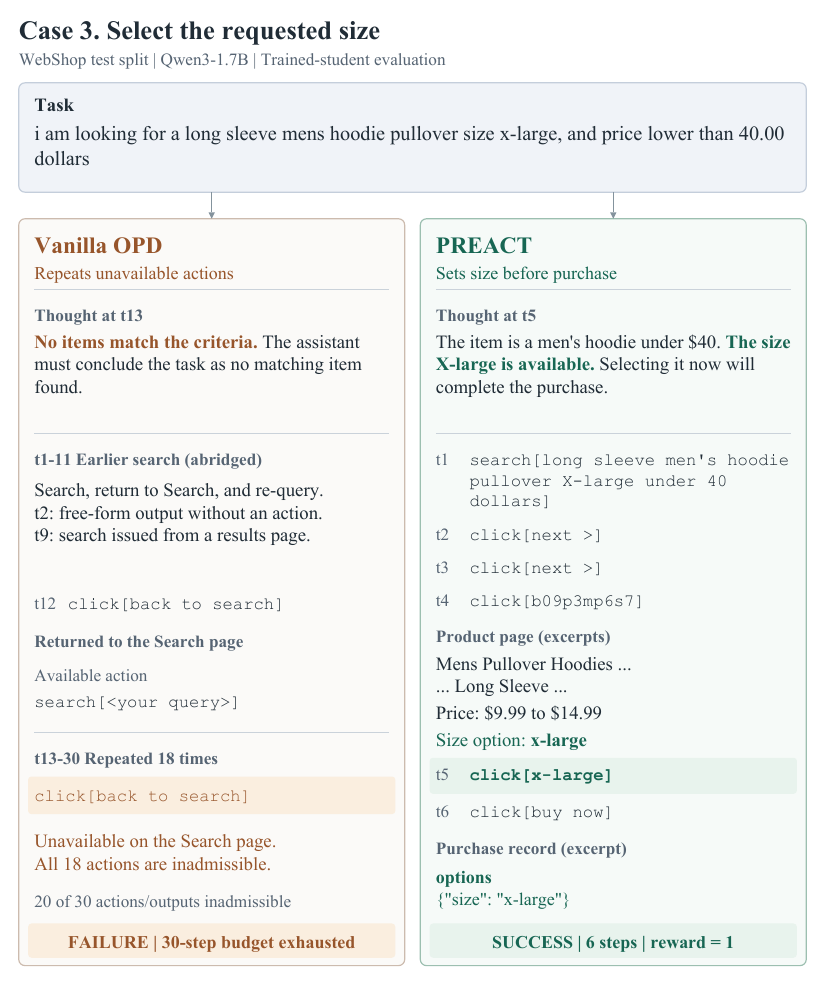}
    \caption{\textbf{WebShop: satisfying the size constraint.}
    PREACT browses to a matching hoodie, selects \texttt{x-large}, and completes the purchase in six steps with reward 1.
    The purchase record confirms the selected size.
    Vanilla OPD exhausts the 30-step budget, including 18 consecutive unavailable back-to-search actions at steps 13--30.
    These are independent Qwen3-1.7B evaluations on \texttt{goal\_4107}.
    Thoughts are verbatim; product details are excerpted and the early Vanilla trajectory is summarized.}
    \label{fig:case-webshop-hoodie}
\end{figure}

\paragraph{WebShop: satisfying the requested size.}
The request in Figure~\ref{fig:case-webshop-hoodie} combines product retrieval with a size constraint: an x-large men's hoodie priced below \$40.
PREACT finds a matching item, explicitly selects \texttt{x-large}, and completes the purchase in six steps, with the selected size recorded in the purchase result.
Vanilla OPD returns to the Search page at step 12, then repeats an unavailable back-to-search action for the remaining 18 steps.

